%% file: main.tex
\documentclass[10pt,twocolumn,letterpaper]{article}

\usepackage[pagenumbers]{cvpr}

\input{preamble}

\definecolor{cvprblue}{rgb}{0.21,0.49,0.74}
\usepackage[pagebackref,breaklinks,colorlinks,allcolors=cvprblue]{hyperref}

\input{paper_metadata}
\usepackage{tcolorbox}
\usepackage{placeins}
\tcbuselibrary{listings,breakable,skins}
\newtcblisting{promptbox}[1]{breakable, enhanced, listing only,
  colback=white, colframe=black!35, colbacktitle=oursrow, coltitle=black,
  fonttitle=\bfseries\footnotesize\raggedright, title={#1}, boxrule=0.4pt, arc=1pt,
  left=3pt, right=3pt, top=2pt, bottom=2pt, before skip=6pt, after skip=8pt,
  listing options={basicstyle=\ttfamily\scriptsize, breaklines=true,
    breakatwhitespace=true, columns=fullflexible, keepspaces=true, breakindent=0pt,
    aboveskip=0pt, belowskip=0pt, escapeinside={(*@}{@*)}}}
\definecolor{revpurple}{RGB}{140,108,186}
\newcommand{\groupc}[2]{\rowcolor{grouprow}\multicolumn{#1}{@{}c@{}}{\textbf{\textit{#2}}}\\}
\newcounter{prompt}
\renewcommand{\theprompt}{S\arabic{prompt}}
\AtEndPreamble{\crefname{prompt}{Prompt}{Prompts}\Crefname{prompt}{Prompt}{Prompts}}

\begin{document}

\maketitle
\authornotes
\raggedbottom

\input{sec/0_abstract}
\input{sec/1_intro}
\input{sec/2_related}
\input{sec/3_method}
\input{sec/5_experiments}
\input{sec/6_analysis}
\input{sec/7_conclusion}
\input{sec/8_llm_usage}
{
    \small
    \bibliographystyle{ieeenat_fullname}
    \bibliography{main}
}

\twocolumn[{\centering\Large\bfseries Appendix\par\vspace{1.5em}}]
\appendix
\setcounter{table}{0}
\setcounter{figure}{0}
\setcounter{equation}{0}
\input{sec/appendix}

\end{document}

%% file: preamble.tex
\newif\ifshowtodos
\showtodostrue
\ifshowtodos
  
  \newcommand{\TODO}[1]{\textbf{\color{red}[TODO: #1]}}
\else
  
  \newcommand{\TODO}[1]{}
\fi

\usepackage{xspace}
\usepackage{multirow}
\usepackage{array}
\usepackage{colortbl}
\usepackage{bm}
\usepackage{algorithm}
\usepackage{algpseudocode}
\usepackage{microtype} %

\newcommand{\method}{HybridSpec-CUA\xspace}
\newcommand{\methodplain}{HybridSpec-CUA\xspace}   %
\newcommand{\weakonly}{Weak-only\xspace}
\newcommand{\strongonly}{Strong-only\xspace}

\newcommand{\wb}{WeaveBench\xspace}
\newcommand{\pih}{Pi\xspace}

\definecolor{oursrow}{RGB}{226,238,250}   %
\definecolor{grouprow}{RGB}{238,238,238}  %
\newcommand{\oursrow}{\rowcolor{oursrow}}
\newcommand{\grouprow}[2]{\rowcolor{grouprow}[0pt][\tabcolsep]\multicolumn{#1}{@{}l}{\textit{#2}}\\}
\newcommand{\best}[1]{\textbf{#1}}
\newcommand{\second}[1]{\underline{#1}}
\newcommand{\up}{$\uparrow$}
\newcommand{\down}{$\downarrow$}
\newcommand{\x}{$\times$}

\newcommand{\captitle}[1]{\textbf{#1}}

\usepackage{afterpage}
\newcommand{\na}{\textendash}

\newcommand{\callpair}[2]{\makebox[22pt][r]{#1}\,/\,\makebox[20pt][l]{#2}}
\newsavebox{\hybridtablebox}
\newcommand{\HybridTable}[3]{%
  \begingroup
  \setlength{\tabcolsep}{3pt}%
  \sbox{\hybridtablebox}{\begin{tabular}{#1}#3\end{tabular}}%
  \setlength{\tabcolsep}{%
    \dimexpr3pt+(\linewidth-\wd\hybridtablebox)/\numexpr2*#2\relax\relax}%
  \begin{tabular}{#1}#3\end{tabular}%
  \endgroup
}

\usepackage{amsthm}
\theoremstyle{plain}

\theoremstyle{definition}

%% file: paper_metadata.tex
\title{\methodplain: Accelerating Long-Horizon Computer-Use Agents\\with Hybrid Interfaces via Irreversibility-Aware Speculation\vspace*{-13pt}}
\author{%
Le Zhou\textsuperscript{1,*}\hspace{0.7em}%
Xichong Zhang\textsuperscript{2,*}\hspace{0.7em}%
Zirui Tang\textsuperscript{1}\hspace{0.7em}%
Linyun Liu\textsuperscript{3,\dag}\hspace{0.7em}%
Zhiyu Li\textsuperscript{3}\hspace{0.7em}%
Xuanhe Zhou\textsuperscript{1,\dag}\hspace{0.7em}%
Fan Wu\textsuperscript{1}\\
\textsuperscript{1}SJTU\quad
\textsuperscript{2}USTC\quad
\textsuperscript{3}MemTensor\\[-13pt]
}
\newcommand{\authornotes}{{\renewcommand{\thefootnote}{}\footnotetext{\textsuperscript{*}Equal contribution.\quad\textsuperscript{\dag}Corresponding authors.}}}

%% file: sec/0_abstract.tex
\begin{abstract}
Long-horizon computer-use tasks with hybrid interfaces combine GUI interaction with command-line execution, incurring substantial overhead from repeated model inference and tool use.
Speculative execution can reduce this overhead, but calls may change the environment before review. Existing designs speculate only on read-only calls, which interrupts hybrid workflows at nearly every step, or rely on snapshots and rollback, which a shared live environment does not provide.
We introduce \method, an irreversibility-aware speculation framework that places review boundaries by irreversibility rather than by state change.
A weak model proposes tool calls, pre-execution checks withhold calls with explicit indicators of irreversible risk, and other calls, including some state-changing ones, remain eligible for speculation.
Periodic review assesses progress from observed outcomes, and final-response review checks whether the evidence supports termination; at each boundary the strong model jointly evaluates executed and pending calls, releases accepted candidates, and corrects deviations from the current state without assuming rollback.
Compared with using the strong model throughout execution, \method reduces strong-model token usage by 87.8\% on OSWorld 2.0 and 84.7\% on \wb, with task scores 2.24 and 1.69 points lower, and achieves a 1.27$\times$ speedup on OSWorld 2.0.
The strong model's role thus shifts from stepwise generation to reviewing a trajectory advanced by the weak model.
\end{abstract}

%% file: sec/1_intro.tex
\section{Introduction}
\label{sec:intro}

\input{fig/teaser}

Computer-use agents perform multi-step tasks across desktop applications, web pages, and files in real software environments~\cite{xie2024osworld}. Recent work combines graphical interaction with command-line interfaces and structured tools~\cite{jia2026osworldmcp,chen2026hybridcua,wang2026hcu}. These hybrid workflows integrate visual interaction and programmatic inspection and modification within a single task trajectory~\cite{li2026weavebench}. Because both interfaces affect the same task environment, subsequent decisions must incorporate actual execution feedback. Repeated model inference incurs substantial overhead over long trajectories~\cite{abhyankar2026osworldhuman}.

To reduce this overhead, prior work lets lightweight models advance tasks and invokes stronger models when progress stalls~\cite{gao2026agentcollab}. Speculative decoding separates proposal from verification, letting a lightweight model draft tokens for a stronger model to verify~\cite{leviathan2023speculative,chen2023speculative}. Related approaches extend speculation to intermediate reasoning~\cite{pan2026specreason} and agent planning~\cite{hua2024interactive,guan2025dsp}. At the action level, executing predicted tool calls ahead of time overlaps execution with reasoning, and later verification decides whether to keep the results~\cite{ye2026speculativeactions,zhong2026dualspec}. Reviewing calls before execution keeps the strong model on the critical path, whereas executing them first lets computer-use actions change the environment before verification.

Existing agent speculation handles effects produced before review in two ways, both of which limit its use in hybrid-interface tasks (\cref{fig:teaser}, middle). Read-only speculation executes only side-effect-free calls in advance and pauses before the first state-changing call~\cite{wang2026specagent,sui2026paste}. Hybrid workflows frequently modify content, files, and application state, so this boundary triggers frequent reviews. Recoverable speculation instead executes calls in snapshots or sandboxes and discards or restores their effects upon rejection~\cite{liu2026smc,yu2026tomasullm,huang2026tclone}. This requires isolating or forking the environment, whereas computer-use agents act on a shared live environment.

We instead place review boundaries according to irreversibility rather than state change. Edits to a working copy may admit correction, whereas deleting the only source file can destroy information needed for recovery. Only calls with explicit risk indicators thus require review before execution, and other calls, including some state-changing operations, can proceed speculatively. Other errors, however, surface only through execution outcomes. Seemingly benign actions may have delayed consequences~\cite{chen2026safepred}, incorrect state assessments can propagate into subsequent decisions~\cite{ma2026longhorizon}, and the lightweight model may terminate prematurely.

Based on these observations, we introduce \method, an irreversibility-aware speculation framework for long-horizon GUI--CLI tasks. Pre-execution checks withhold flagged calls for review, periodic review assesses progress from observed outcomes, and final-response review checks the evidence for termination. At each review, the strong model jointly assesses executed and pending calls, releases accepted candidates, and corrects deviations from the current state without assuming rollback. The strong model thus moves from stepwise generation to review and correction.

We evaluate \method on OSWorld 2.0~\cite{yuan2026osworld2} and WeaveBench. It uses $87.8\%$ and $84.7\%$ fewer strong-model tokens than \strongonly, with task scores $2.24$ and $1.69$ points lower (\cref{fig:teaser}, bottom). On OSWorld 2.0, it achieves the highest success rate at $23.40\%$ and a $1.27\times$ speedup. On both benchmarks, it surpasses the adapted AgentCollab and SpecAgent in success rate and task score (\cref{tab:main}).

Our main contributions are as follows:
\begin{itemize}
    \item We introduce irreversibility-aware speculation for hybrid-interface tasks, using identifiable risks of irreversibility to place review boundaries while keeping selected state-changing operations eligible for speculation.
    \item We develop an execution protocol in which review jointly assesses executed state-changing calls and pending candidates, selectively releases the accepted ones, and corrects deviations forward from the current environment state without assuming that executed calls can be rolled back.
    \item We evaluate task quality, execution time, and strong-model usage on two computer-use benchmarks, with ablations examining the effects of review triggers, review intervals, and different weak--strong model pairs.
\end{itemize}

%% file: fig/teaser.tex
\begin{figure}[!t]
  \centering
  \includegraphics[width=\columnwidth]{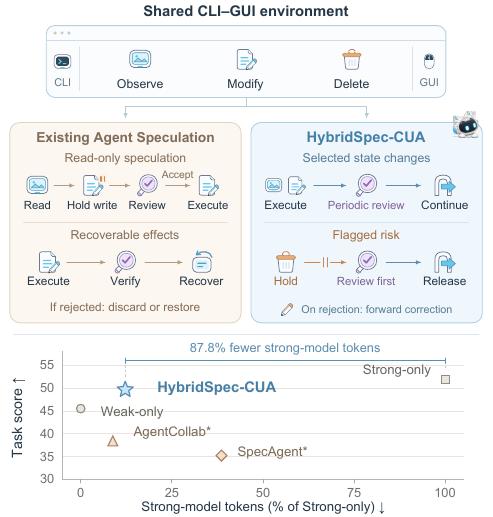}
  \caption{\captitle{Agent speculation in a shared CLI--GUI environment.}
  \textbf{Top:} schematic interaction through both interfaces.
  \textbf{Middle:} representative designs restrict speculation to read-only calls or rely on recoverable effects. \method permits selected state changes under periodic review and holds flagged calls for prior review. Accepted pending calls execute before any required forward correction.
  \textbf{Bottom:} OSWorld 2.0 task scores (0--100) and strong-model tokens relative to \strongonly. Asterisks mark baselines adapted to the shared runtime.}
  \label{fig:teaser}
\end{figure}

%% file: sec/2_related.tex
\section{Related work}
\label{sec:related}

\subsection{Computer-use agents}
\label{sec:rel_cua}

Computer-use agents combine graphical interaction with programmatic tools. Benchmarks cover web navigation~\cite{zhou2024webarena}, terminal operation~\cite{merrill2026terminalbench}, desktop tasks~\cite{xie2024osworld,yuan2026osworld2}, and structured tool invocation~\cite{jia2026osworldmcp}. Systems coordinate GUI and coding agents~\cite{song2025coact1}, expose unified visual and programmatic interfaces~\cite{wang2026hcu,zhou2026opengcua}, and learn interface selection~\cite{chen2026hybridcua,hu2026toolcua}. Hybrid trajectory construction and iterative training further improve these capabilities~\cite{shi2026cuauniverse,yu2026cuamaster}. WeaveBench evaluates GUI and CLI/code coordination within long-horizon tasks~\cite{li2026weavebench}. NOVA separates trusted planning from untrusted observations to protect against prompt injection~\cite{foerster2026camels}.

Beyond task completion, recent studies examine inference overhead and interaction efficiency~\cite{abhyankar2026osworldhuman,bai2026efficientgui}. Methods reduce action-selection costs by reusing computation across steps~\cite{li2026guiflow,park2026pastforward} or scoring candidates without autoregressive decoding~\cite{wang2026guijepa}. Executable programs~\cite{zhong2026actionengine} and programmable terminal interfaces~\cite{lu2026cuawright} reduce planning and interaction overhead. Step-level optimization invokes stronger models at semantic checkpoints or when progress stalls~\cite{wei2026steplevel}.

\input{fig/framework}

\subsection{Speculative acceleration}
\label{sec:rel_spec}

Speculative methods separate proposal from verification across token generation, intermediate reasoning, and visual processing. Token-level methods verify drafts in parallel while preserving the target distribution~\cite{leviathan2023speculative,chen2023speculative}, with extensions to batched agent inference~\cite{wang2026agentspec} and throughput-aware verification~\cite{wang2026hybridspec} for hybrid GDN--MoE architectures~\cite{qwen38next}. Reasoning-level approaches exploit semantic flexibility in intermediate steps~\cite{pan2026specreason} or delegate reflective steps to stronger models~\cite{yang2025specthinking}. Multimodal extensions support video frame selection~\cite{hu2026drafts} and early stopping of visual tool chains~\cite{huang2026speceyes}.

Beyond model inference, agent-level speculation accelerates planning~\cite{hua2024interactive,guan2025dsp} and anticipates subsequent tool calls~\cite{ye2026speculativeactions}. Serving systems overlap tool execution with generation~\cite{sui2026paste,bai2026spork}, while proposal training~\cite{ji2026speculate,xu2026leap}, action--observation prediction~\cite{chen2026aospec}, and cross-task memory~\cite{li2026specmemory} support candidate construction and reuse. IdleSpec uses waiting time for additional planning~\cite{choi2026idlespec}, whereas Skim exploits website structure to construct verified fast paths~\cite{wong2026skim}. DualSpec uses confidence-based semantic verification to adapt speculation to search and page visits~\cite{zhong2026dualspec}. Complementary methods use query routing~\cite{ding2024hybridllm,ong2025routellm}, model cascades~\cite{chen2023frugalgpt}, stronger-model assistance at critical tokens~\cite{huang2026relayllm}, or progress-based switching between weak and strong models~\cite{gao2026agentcollab}.

For state-changing actions, speculation must account for environmental effects produced before verification. SpecAgent restricts pre-review execution to read-only calls and semantically verifies trajectory prefixes~\cite{wang2026specagent}. Other methods isolate speculative execution in snapshots or sandboxes before commitment~\cite{liu2026smc,yu2026tomasullm}, while TClone supports GUI workspace branching and rollback~\cite{huang2026tclone}. TaskVM labels actions as reversible, compensatable, or irreversible to expose the limits of recovery~\cite{yang2026taskvm}, while certified speculation uses feasibility checks and calibrated regret bounds in constrained decision problems~\cite{zhou2026certified}. \method operates in a shared live environment, withholding calls flagged as potentially irreversible while permitting other calls, including state-changing operations, between review boundaries. Periodic semantic review assesses progress, with deviations corrected from the current state without assuming rollback.

%% file: fig/framework.tex
\begin{figure*}[t]
  \centering
  \includegraphics[width=\textwidth]{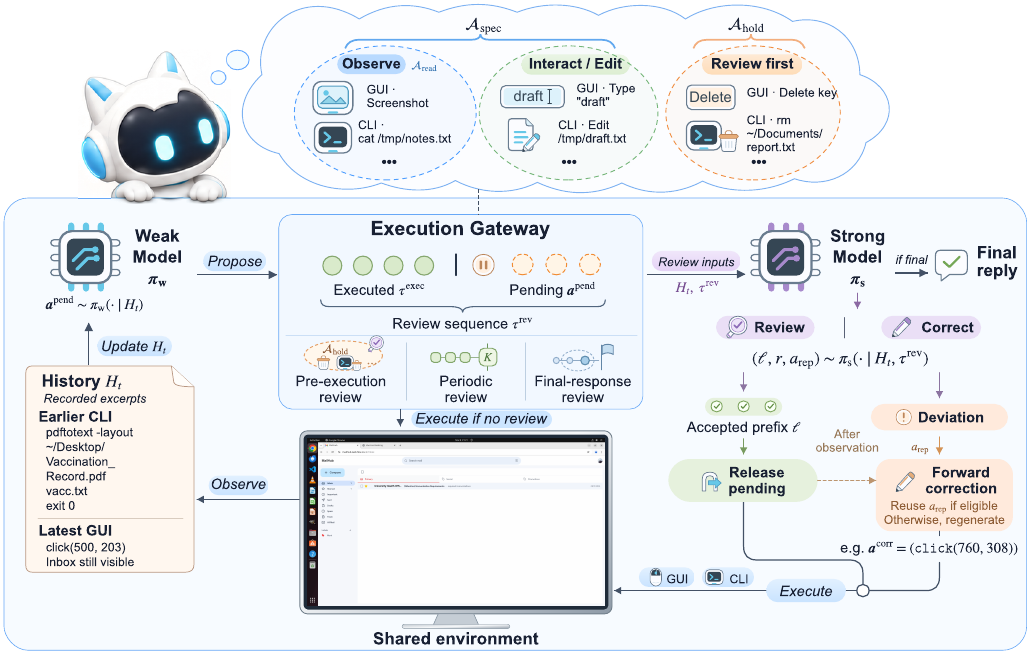}
  \caption{\captitle{Overview of \method.} The weak policy proposes CLI/GUI calls. The gateway triggers pre-execution, periodic, or final-response review by the strong policy. Accepted pending calls execute first. Rejected segments undergo forward correction through an eligible reviewer replacement or newly generated calls. Entirely read-only segments bypass periodic review. Call counts are schematic, and history snippets are nonconsecutive recorded excerpts.}
  \label{fig:method}
\end{figure*}

%% file: sec/3_method.tex
\section{Method}
\label{sec:method}

\input{alg/hybridspec}

\subsection{Overview}
\label{sec:overview}

\method coordinates CLI and GUI operations through irreversibility-aware speculation. A weak policy $\pi_{\mathrm w}$ proposes candidate tool calls, while a strong policy $\pi_{\mathrm s}$ reviews trajectories at selected boundaries and guides correction from actual execution outcomes when needed. This process allows the weak policy to advance the task while the strong policy assesses candidate trajectories and corrects deviations. \Cref{fig:method} presents the overall framework and its review paths.

\method controls speculative execution at the tool-call level. Each call $a=(f,\theta)$ specifies a tool $f$ and its operation and inputs $\theta$. CLI calls specify commands or scripts, whereas GUI calls specify interface operations and the required coordinates, text, or keys. A call may comprise multiple underlying operations but counts once within the speculative window. After the preceding batch returns its results, the interaction history is
\begin{equation}
 H_t=\left(u,(a_1,o_1),\ldots,(a_t,o_t)\right),
 \label{eq:history}
\end{equation}
where $u$ is the task input, $o_i$ is the observation returned by $a_i$, and $t$ counts completed tool calls rather than model requests. The history retains all executed calls and their observations, including those of calls that review later rejects.

Given the current interaction history $H_t$, the weak policy generates pending calls:
\begin{equation}
 \boldsymbol a^{\mathrm{pend}}
 =\left(a^{\mathrm{pend}}_1,\ldots,a^{\mathrm{pend}}_{n_{\mathrm{pend}}}\right)
 \sim\pi_{\mathrm w}(\,\cdot\mid H_t).
 \label{eq:draft}
\end{equation}
Here, $n_{\mathrm{pend}}$ counts calls in the current response, and $\mathrm{pend}$ indicates that they have not executed. These calls are generated jointly from $H_t$, with local indices specifying response order without requiring sequential execution. \method determines whether review is needed before release and updates the history once authorized calls return their observations. \Cref{alg:main} summarizes the complete procedure, where $y$ denotes a model response and $x_{\mathrm{rej}}$ the first rejected call or final reply. We next describe review triggers, semantic review and selective release, and forward correction.

\subsection{Irreversibility-aware speculation}
\label{sec:gateway}

\method combines irreversibility-aware and periodic review to address risks identifiable before execution and trajectory deviations revealed through interaction. The former intervenes before calls with explicit risk indicators execute, while the latter uses accumulated observations to assess task progress. In the current execution context, let $\mathcal A_{\mathrm{hold}}$ contain calls requiring prior review. The remaining calls form the speculative execution set:
\begin{equation}
 \mathcal A_{\mathrm{spec}}=\mathcal A\setminus\mathcal A_{\mathrm{hold}},
 \qquad \mathcal A_{\mathrm{read}}\subseteq\mathcal A_{\mathrm{spec}},
 \label{eq:action-classes}
\end{equation}
where $\mathcal A$ is the tool-call space and $\mathcal A_{\mathrm{read}}$ contains calls classified as read-only. Speculative execution thus also permits state-changing calls that do not trigger interception rules, without guaranteeing their correctness for the task.

The pre-execution check examines operation information exposed by CLI and GUI calls. For CLI calls, it inspects commands, arguments, and target paths for operations such as file deletion and overwriting protected inputs. For GUI calls, it checks operation sequences for deletion keys, select-all followed by erasure, and entry of destructive commands. Click coordinates alone do not establish the target control's semantics and therefore cannot determine irreversibility. If any pending call belongs to $\mathcal A_{\mathrm{hold}}$, \method withholds the entire response for review together with the preceding unreviewed execution segment.

Periodic review complements these checks by using returned observations to identify deviations that do not trigger interception. Let $n_{\mathrm{exec}}$ count executed but unreviewed calls and $n_{\mathrm{pend}}$ count pending calls in the current response. The candidate segment has length:
\begin{equation}
 n=n_{\mathrm{exec}}+n_{\mathrm{pend}}.
 \label{eq:segment-length}
\end{equation}
We use $K$ as the call-count threshold for periodic review. When $n\ge K$ and the segment contains a non-read-only call, the strong model reviews the segment before releasing the current response. Entirely read-only segments are automatically accepted upon reaching the threshold. The count includes the entire current response, so $K$ triggers review without strictly bounding segment length.

When the weak model returns a final response without tool calls, \method reviews it together with the preceding unreviewed trajectory to assess whether the evidence supports termination. This check covers termination before the periodic threshold is reached. If the candidate is not fully accepted, forward correction follows.

\subsection{Semantic review and selective release}
\label{sec:verification}

At each review boundary, the strong model jointly assesses the executed speculative segment and the pending calls, using observed outcomes and proposed operations to evaluate task consistency. Let $\tau^{\mathrm{exec}}$ denote the executed trajectory awaiting review. The review sequence is
\begin{equation}
 \tau^{\mathrm{rev}}=\tau^{\mathrm{exec}}\mathbin{\Vert}
 \left((a^{\mathrm{pend}}_j,\bot)\right)_{j=1}^{n_{\mathrm{pend}}},
 \label{eq:review-scope}
\end{equation}
where $\Vert$ denotes concatenation and $\bot$ indicates an unexecuted call without an observation. The interaction history $H_t$ provides the full task and execution context, while $\tau^{\mathrm{rev}}$ specifies the candidate segment under review.

Semantic review assesses task correctness without requiring an exact match to calls independently generated by the strong model~\cite{wang2026specagent}. The strong policy identifies the longest acceptable prefix and provides corrective feedback for the first rejected call:
\begin{equation}
 (\ell,r,a_{\mathrm{rep}})
 \sim\pi_{\mathrm s}(\,\cdot\mid H_t,\tau^{\mathrm{rev}}),
 \label{eq:review}
\end{equation}
where $\ell\in\{0,\ldots,n\}$ is the accepted prefix length, $r$ is corrective feedback, and $a_{\mathrm{rep}}$ is an optional replacement call. When the available evidence supports a corrective operation, the strong model proposes this replacement for the first rejected call within the same review response. The replacement remains subject to reuse checks. Neither feedback nor replacement is required for full acceptance.

Selective release converts the review result into execution permission for the current response. Since the first $n_{\mathrm{exec}}$ calls have already executed, the number of newly authorized calls is
\begin{equation}
 n_{\mathrm{acc}}=\max\!\left\{0,\ell-n_{\mathrm{exec}}\right\}.
 \label{eq:accepted-pending}
\end{equation}
\method releases the pending prefix $\boldsymbol a^{\mathrm{rel}}=(a^{\mathrm{pend}}_1,\ldots,a^{\mathrm{pend}}_{n_{\mathrm{acc}}})$ and discards the remaining unexecuted candidates. When $\ell=n$, all pending calls are released. When $\ell<n_{\mathrm{exec}}$, rejection occurs within the executed segment, and no pending call is released. Executed calls and their observations remain in the history so that subsequent correction accounts for their actual effects.

\subsection{Forward correction}
\label{sec:correction}

When review does not fully accept the candidate segment or final reply, \method performs forward correction from the actual execution state without assuming that executed operations can be rolled back. Any accepted pending prefix executes first, yielding
\begin{equation}
 \tau^{\mathrm{rel}}=\left((a^{\mathrm{pend}}_j,o^{\mathrm{rel}}_j)\right)_{j=1}^{n_{\mathrm{acc}}},
 \label{eq:released-trajectory}
\end{equation}
where $o^{\mathrm{rel}}_j$ is the observation returned by a newly released call. The interaction history becomes
\begin{equation}
 H_{t+n_{\mathrm{acc}}}=H_t\mathbin{\Vert}\tau^{\mathrm{rel}}.
 \label{eq:current-history}
\end{equation}
When $n_{\mathrm{acc}}=0$, the appended sequence is empty and the history remains $H_t$. Correction uses the recorded execution history and any newly returned observations.

\method constructs the corrective call sequence by reusing a reviewer-proposed replacement or requesting fresh generation~\cite{wang2026specagent}. When $n_{\mathrm{acc}}=0$ and the review provides a replacement that passes reuse checks, it adopts this call directly:
\begin{equation}
 \boldsymbol a^{\mathrm{corr}}=(a_{\mathrm{rep}}).
 \label{eq:replacement-reuse}
\end{equation}
Reusing the replacement avoids an additional strong-model generation request. Reuse requires an available tool and all mandatory arguments, excluding unchanged retries of the rejected call and repetitions of executed non-read-only calls.

Otherwise, the strong policy generates corrective calls from the updated history, the first rejected call or final reply $x_{\mathrm{rej}}$, and review feedback:
\begin{equation}
 \boldsymbol a^{\mathrm{corr}}\sim\pi_{\mathrm s}\!\left(
 \,\cdot\mid H_{t+n_{\mathrm{acc}}},x_{\mathrm{rej}},r\right).
 \label{eq:correction}
\end{equation}
Here, $\boldsymbol a^{\mathrm{corr}}$ may contain one or more tool calls. When an accepted pending prefix executes first, fresh generation uses its observations rather than the earlier replacement. The correction context distinguishes withheld candidates from rejected or subsequent calls that have already executed.

Strong corrective calls execute without further speculative review. Observations are appended to the history, and the review buffer is cleared before the weak policy starts a new speculative segment. A fresh corrective response without tool calls ends execution with a final reply.

%% file: alg/hybridspec.tex
\begin{algorithm}[t]
\small
\caption{Irreversibility-aware speculation for hybrid-interface agents}
\label{alg:main}
\begin{algorithmic}[1]
\Require Task $u$, policies $\pi_{\mathrm w},\pi_{\mathrm s}$, threshold $K$
\Ensure Final response to $u$
\Statex $y$: model response; $x_{\mathrm{rej}}$: first rejected call or reply.
\State $H_0\gets(u)$, $t\gets0$, $\tau^{\mathrm{exec}}\gets()$
\While{the task remains active}
    \State $y\sim\pi_{\mathrm w}(\cdot\mid H_t)$ \Comment{Draft response}
    \State Extract $\boldsymbol a^{\mathrm{pend}}$ from $y$; use $()$ if absent
    \State $n_{\mathrm{exec}}\gets|\tau^{\mathrm{exec}}|$, $n_{\mathrm{pend}}\gets|\boldsymbol a^{\mathrm{pend}}|$
    \State $n\gets n_{\mathrm{exec}}+n_{\mathrm{pend}}$
    \If{$n_{\mathrm{pend}}>0$ and no pending call is in $\mathcal A_{\mathrm{hold}}$}
        \If{$n<K$ or the entire segment is in $\mathcal A_{\mathrm{read}}$}
            \State Execute $\boldsymbol a^{\mathrm{pend}}$; collect $\tau^{\mathrm{rel}}$ \Comment{Speculate}
            \State $H_{t+n_{\mathrm{pend}}}\gets H_t\mathbin{\Vert}\tau^{\mathrm{rel}}$
            \State $t\gets t+n_{\mathrm{pend}}$, $\tau^{\mathrm{exec}}\gets\tau^{\mathrm{exec}}\mathbin{\Vert}\tau^{\mathrm{rel}}$
            \State If $n\ge K$, set $\tau^{\mathrm{exec}}\gets()$ \Comment{Read-only acceptance}
            \State \textbf{continue}
        \EndIf
    \EndIf
    \State $\tau^{\mathrm{rev}}\gets\tau^{\mathrm{exec}}\mathbin{\Vert}\bigl((a_j^{\mathrm{pend}},\bot)\bigr)_{j=1}^{n_{\mathrm{pend}}}$ \Comment{Pending calls}
    \If{$n_{\mathrm{pend}}=0$}
        \State Review $y$ and $\tau^{\mathrm{rev}}$ with $\pi_{\mathrm s}$ using $H_t$
        \State On full acceptance, \Return $y$ \Comment{Verify termination}
        \State Read $r$ and optional $a_{\mathrm{rep}}$; set $n_{\mathrm{acc}}\gets0$
        \State Record $x_{\mathrm{rej}}$ and its execution status
    \Else
        \State $(\ell,r,a_{\mathrm{rep}})\sim\pi_{\mathrm s}(\cdot\mid H_t,\tau^{\mathrm{rev}})$ \Comment{Review}
        \State $n_{\mathrm{acc}}\gets\max\{0,\ell-n_{\mathrm{exec}}\}$ \Comment{Release count}
        \State $\boldsymbol a^{\mathrm{rel}}\gets(a_1^{\mathrm{pend}},\ldots,a_{n_{\mathrm{acc}}}^{\mathrm{pend}})$
        \State If $\ell<n$, record rejected call $x_{\mathrm{rej}}$ and its status
        \State Discard the remaining unexecuted candidates
        \State Execute $\boldsymbol a^{\mathrm{rel}}$; collect $\tau^{\mathrm{rel}}$ \Comment{Await results}
        \State $H_{t+n_{\mathrm{acc}}}\gets H_t\mathbin{\Vert}\tau^{\mathrm{rel}}$
        \State $t\gets t+n_{\mathrm{acc}}$
        \If{$\ell=n$}
            \State $\tau^{\mathrm{exec}}\gets()$; \textbf{continue}
        \EndIf
    \EndIf
    \If{$n_{\mathrm{acc}}=0$ and $a_{\mathrm{rep}}$ passes reuse checks}
        \State $\boldsymbol a^{\mathrm{corr}}\gets(a_{\mathrm{rep}})$ \Comment{No further generation}
    \Else
        \State $y\sim\pi_{\mathrm s}(\cdot\mid H_t,x_{\mathrm{rej}},r)$ \Comment{Use the updated state}
        \State If $y$ contains no tool calls, \Return $y$
        \State Extract $\boldsymbol a^{\mathrm{corr}}$ from $y$
    \EndIf
    \State Execute $\boldsymbol a^{\mathrm{corr}}$; collect $\tau^{\mathrm{corr}}$
    \State $H_{t+|\boldsymbol a^{\mathrm{corr}}|}\gets H_t\mathbin{\Vert}\tau^{\mathrm{corr}}$
    \State $t\gets t+|\boldsymbol a^{\mathrm{corr}}|$, $\tau^{\mathrm{exec}}\gets()$
\EndWhile
\end{algorithmic}
\end{algorithm}

%% file: sec/5_experiments.tex
\section{Experiments}
\label{sec:experiments}

\input{fig/table_main}

\subsection{Experimental setup}
\label{sec:setup}

\paragraph{Benchmarks.}
(1) \textbf{OSWorld 2.0}~\cite{yuan2026osworld2} evaluates long-horizon computer use on 108 everyday and professional workflows, scoring each task with task-specific checkpoints.
We evaluate the 94 tasks that can be executed in our environment.
(2) \textbf{WeaveBench}~\cite{li2026weavebench} contains 114 tasks across eight real-world domains, each requiring GUI and CLI/code operations within a single trajectory.
We evaluate a fixed subset of 56 tasks, with seven tasks from each domain.

\paragraph{Baselines.}
We compare (1) \textbf{\weakonly} and (2) \textbf{\strongonly}, which use one model throughout, with two adapted frameworks.
(3) \textbf{AgentCollab\textsuperscript{*}}~\cite{gao2026agentcollab} invokes the strong model when progress self-evaluation indicates stalled execution.
(4) \textbf{SpecAgent\textsuperscript{*}}~\cite{wang2026specagent} uses strong-model prefix verification while restricting pre-review execution to read-only calls.
\method instead withholds calls identified as potentially irreversible and allows other state-changing calls before review; asterisks denote adaptations to the shared GUI--CLI runtime.

\paragraph{Implementation details.}
All methods run on \pih, a minimal and extensible terminal agent harness, configured with GUI, shell, and file tools in a hybrid setup informed by WeaveBench's runner.
The default weak and strong models are Qwen3.8-Flash and Qwen3.8-Max, which receive screenshots and textual tool outputs.
WeaveBench outputs are graded with GPT-6.1-terra.
Within each benchmark, methods share tools, initialization, and budgets, with at most 150 turns and three hours per task.
\method enables gate and final review with $K=5$.

\input{fig/table_review_interval}

\paragraph{Evaluation metrics.}
(1) \textbf{Task quality:} Success Rate (SR, \%) uses OSWorld 2.0 Binary and WeaveBench PassRate at a threshold of $0.8$; Task Score (0--100) averages Partial and Overall scores; Gap (Gap, \%) is the fraction of the weak-to-strong score gap recovered.
(2) \textbf{Efficiency:} Execution Time (min/task) excludes setup, warmup, and grading, Speedup ($\times$) divides \strongonly time by method time, Tool Calls and Latency (Lat., s/call) count invocations and per-task runtime per call, and Eff.\ (score/min) divides mean score by mean runtime. Timing comparisons span separate campaigns.
(3) \textbf{Model usage:} Model Calls counts weak/strong requests, including checks, reviews, and corrections, and Rel.\ Tokens expresses strong-model input-plus-output tokens as a percentage of \strongonly over the same tasks.

\Cref{sec:supp:tasks,sec:supp:impl,sec:supp:baseline,sec:supp:metrics} detail task selection, baseline adaptations, execution protocols, and metric definitions for the shared task sets of both benchmarks.

\subsection{Main results}
\label{sec:main}

\paragraph{Performance on OSWorld 2.0.}
\method improves task completion while reducing reliance on the strong model (\cref{tab:main}).
It recovers 65.1\% of the weak-to-strong score gap using 12.2\% of \strongonly tokens, with a 1.274$\times$ speedup.
Success rate reaches 23.40\%, above both single-model baselines at 21.28\%, although mean score remains below \strongonly.
The two metrics diverge because review returns tasks that the weak model would otherwise abandon, raising full completion above both baselines, whereas \strongonly retains higher checkpoint attainment on tasks that neither method completes and therefore achieves a higher aggregate mean.

\paragraph{Performance on WeaveBench.}
\method provides the strongest task quality among the evaluated two-model methods, rather than the shortest runtime.
It recovers 75.9\% of the score gap with 15.3\% of \strongonly tokens.
Both quality metrics exceed AgentCollab\textsuperscript{*} at the expense of 3.3 additional minutes and SpecAgent\textsuperscript{*}, with less than half its runtime.
These comparisons favor \method when task quality takes priority, although its speedup stays at 1.041$\times$ because per-call time falls by 18.2\% while tool calls rise by 17.4\%.

\paragraph{Comparison with adapted frameworks.}
Strong-model invocation frequency alone does not explain the quality differences between frameworks.
SpecAgent\textsuperscript{*} makes nearly one strong-model request per weak-model request, because its read-only boundary triggers review at almost every step, and it scores below \method on both benchmarks while taking the longest on \wb.
Conversely, AgentCollab\textsuperscript{*} uses fewer strong-model requests and runs faster, yet scores below \weakonly on OSWorld 2.0, where its self-evaluation often ends a task before the accumulated evidence supports termination.
These two failure modes correspond to the read-only and recoverability limits of existing speculation, and neither is resolved by adjusting strong-model call frequency.

\input{fig/trajectory_case}

\paragraph{Model usage and efficiency.}
Strong-model token savings arise from both fewer requests and lower average token usage per request: on OSWorld 2.0, requests fall to 26.5\% of \strongonly usage, whereas tokens fall to 12.2\%.
Reviews account for most strong-model requests, and about half of rejections at $K=5$ reuse the reviewer replacement instead of generating anew.
On \wb, fewer strong-model requests do not shorten trajectories proportionally, so end-to-end gains depend on call cost and trajectory length together.

\subsection{Ablations}
\label{sec:ablation}

\paragraph{Review triggers.}
The three triggers cover distinct execution boundaries, and removing any one reduces both quality metrics (\cref{tab:components}).
Removing final review produces the largest drops, from 49.68 to 41.12 in score and from 23.40\% to 14.89\% in success rate, although it averages only 0.6 checks per task: a rejected final reply costs few requests yet often prevents the weak model from ending a task whose evidence remains incomplete, as in AgentCollab\textsuperscript{*}.
Removing the gate lowers success rate more than mean score, whereas removing periodic review does the reverse: interception saves tasks otherwise lost to an irreversible call, while observation-based review mainly recovers partial progress.

\paragraph{Review threshold.}
The threshold sets how much evidence accumulates before periodic review (\cref{tab:review-interval}).
With gate and final review retained, $K=5$ yields the highest score and success rate on both benchmarks.
Reducing $K$ to three more than doubles periodic reviews yet lowers both quality metrics, because frequent interruption breaks up speculation and spends strong-model turns on correction.
Larger thresholds leave fewer opportunities to detect deviation, and their runtime effect is not monotonic.
Disabling it at the same horizon reduces OSWorld 2.0 score from 49.68 to 48.41 and increases runtime from 51.0 to 54.4 minutes, so gate and final checks alone do not recover full quality or efficiency.
On \wb, the disabled variant runs faster but uses a ten-call horizon, which prevents attributing the difference solely to periodic review.
Positive-score fractions in \cref{tab:review-interval} count tasks with a rejection ending above zero, so they measure partial recovery rather than full completion.

\input{fig/table_ablation_pair}

\paragraph{Model pairs.}
The score benefit extends to GLM-5.3-Flash/Kimi-K3.1-Pro, with a different balance between checkpoint attainment and full completion (\cref{tab:model-pair}).
\method achieves a score of 45.91 versus 44.40 for \strongonly, giving 119.0\% gap recovery.
Success remains at the \weakonly level of 17.20\% and speedup at 1.022$\times$, so the mean-score benefit carries over to a less capable pair without improving full completion or speed.

%% file: fig/table_main.tex
\begin{table*}[t]
\caption{\captitle{Task quality and resource usage on OSWorld 2.0 and WeaveBench.} SR and Score are success rate and mean task score; Gap is the recovered weak-to-strong score gap. Time is mean runtime per task, Lat.\ is time per tool call, and Eff.\ is mean score per minute. Model Calls gives weak/strong requests per task, and Rel.\ Tokens expresses strong-model tokens as a percentage of \strongonly. Aggregation follows \cref{sec:setup}. Asterisks mark adaptations; bold and underline mark the best and second-best arrowed values.}
\label{tab:main}
\centering
\small
\begingroup
\renewcommand{\arraystretch}{1.18}
\setlength{\tabcolsep}{3.7pt}
\setlength{\extrarowheight}{1pt}
\newcommand{\mainbenchmark}[1]{\rowcolor{grouprow}\multicolumn{11}{c}{\textbf{#1}}\\}
\begin{tabular}{l*{10}{c}}
\toprule
\multirow[c]{3}{*}{\textbf{Method}}
& \multicolumn{3}{c}{\textbf{Quality}}
& \multicolumn{5}{c}{\textbf{Efficiency}}
& \multicolumn{2}{c}{\textbf{Model Usage}} \\
\cmidrule(lr){2-4}\cmidrule(lr){5-9}\cmidrule(l){10-11}
& \textbf{SR}\,\up & \textbf{Score}\,\up & \textbf{Gap}\,\up
& \textbf{Time}\,\down & \textbf{Speedup}\,\up & \textbf{Tool Calls}
& \textbf{Lat.} & \textbf{Eff.}\,\up & \textbf{Model Calls} & \textbf{Rel. Tokens} \\
& (\%) & (0--100) & (\%) & (min/task) & ($\times$)
& (calls/task) & (s/call) & (score/min) & (calls/task) & (\%) \\
\midrule
\mainbenchmark{\textit{OSWorld 2.0}}
\weakonly & \second{21.28} & 45.52 & \na & \best{40.0} & \best{1.624} & 115.2 & 20.3 & \best{1.14} & \callpair{110.4}{0.0} & 0.0 \\
\strongonly & \second{21.28} & \best{51.92} & \na & 64.9 & 1.000 & 100.9 & 37.9 & 0.80 & \callpair{0.0}{96.2} & 100.0 \\
AgentCollab\textsuperscript{*}~\cite{gao2026agentcollab} & 13.83 & 38.33 & \second{-112.3} & \second{41.2} & \second{1.576} & 87.5 & 27.5 & 0.93 & \callpair{96.7}{11.9} & 8.8 \\
SpecAgent\textsuperscript{*}~\cite{wang2026specagent} & 10.64 & 35.22 & -161.0 & 64.4 & 1.008 & 78.3 & 49.4 & 0.55 & \callpair{78.0}{75.9} & 38.6 \\
\oursrow \textbf{\methodplain} & \best{23.40} & \second{49.68} & \best{65.1} & 51.0 & 1.274 & 104.9 & 27.5 & \second{0.97} & \callpair{101.8}{25.5} & 12.2 \\
\midrule
\mainbenchmark{\textit{WeaveBench}}
\weakonly & 12.50 & 49.97 & \na & \second{64.3} & \second{1.055} & 110.0 & 33.9 & 0.78 & \callpair{116.2}{0.0} & 0.0 \\
\strongonly & \best{23.21} & \best{56.99} & \na & 67.9 & 1.000 & 89.1 & 45.8 & 0.84 & \callpair{0.0}{90.7} & 100.0 \\
AgentCollab\textsuperscript{*}~\cite{gao2026agentcollab} & 16.07 & 54.50 & \second{64.5} & \best{61.9} & \best{1.097} & 99.4 & 36.1 & \best{0.88} & \callpair{126.3}{8.2} & 5.4 \\
SpecAgent\textsuperscript{*}~\cite{wang2026specagent} & 10.71 & 50.89 & 13.1 & 133.0 & 0.510 & 82.7 & 96.4 & 0.38 & \callpair{87.6}{83.3} & 49.4 \\
\oursrow \textbf{\methodplain} & \second{17.86} & \second{55.30} & \best{75.9} & 65.2 & 1.041 & 104.6 & 37.4 & \second{0.85} & \callpair{110.8}{27.0} & 15.3 \\
\bottomrule
\end{tabular}
\par\smallskip
\endgroup
\end{table*}

%% file: fig/table_review_interval.tex
\begin{table*}[t]
\caption{\captitle{Periodic review thresholds with gate and final review enabled.} G/P/F are mean per-task gate, periodic, and final review counts; Rej.\ is the share of completed reviews that reject; Fused is the share of rejections where the reviewer replacement is selected; Pos.\ is the positive-score fraction among tasks with rejections. Off disables periodic review at a five-call horizon on OSWorld 2.0 and a ten-call horizon on \wb. Shading marks $K=5$.}
\label{tab:review-interval}
\centering
\small
\renewcommand{\arraystretch}{1.15}
\HybridTable{lcccccccc}{9}{%
\toprule
& \multicolumn{2}{c}{Quality} & \multicolumn{2}{c}{Efficiency} & \multicolumn{4}{c}{Review behavior} \\
\cmidrule(lr){2-3}\cmidrule(lr){4-5}\cmidrule(l){6-9}
$K$ & SR\,\up & Score\,\up & Time\,\down & Speedup\,\up & Reviews & Rej. & Fused & Pos. \\
& (\%) & (0--100) & (min/task) & (\x) & (G/P/F) & (\%) & (\%) & (\%) \\
\midrule
\rowcolor{grouprow}\multicolumn{9}{c}{\textbf{\textit{OSWorld 2.0}}}\\
3 & 15.96 & 42.35 & 72.0 & 0.902 & 1.7/30.1/0.7 & 39.2 & 51.6 & 68.2 \\
\oursrow 5 & 23.40 & 49.68 & 51.0 & 1.274 & 1.6/19.0/0.6 & 37.6 & 49.9 & 70.0 \\
7 & 17.02 & 43.32 & 56.9 & 1.141 & 1.4/12.6/0.7 & 39.3 & 40.3 & 68.2 \\
10 & 18.09 & 44.47 & 45.4 & 1.430 & 1.3/9.4/0.8 & 40.1 & 44.4 & 65.0 \\
Off & 21.28 & 48.41 & 54.4 & 1.193 & 1.8/0.0/0.8 & 25.7 & 47.6 & 76.0 \\
\midrule
\rowcolor{grouprow}\multicolumn{9}{c}{\textbf{\textit{WeaveBench}}}\\
3 & 10.71 & 50.39 & 81.6 & 0.831 & 2.0/31.4/0.7 & 37.9 & 56.7 & 80.4 \\
\oursrow 5 & 17.86 & 55.30 & 65.2 & 1.041 & 1.8/19.6/0.7 & 41.6 & 51.6 & 85.5 \\
7 & 14.29 & 50.06 & 39.3 & 1.726 & 2.2/14.3/0.6 & 43.2 & 48.9 & 80.8 \\
10 & 14.29 & 45.06 & 68.6 & 0.989 & 1.3/10.0/0.6 & 37.7 & 54.4 & 67.9 \\
Off & 14.29 & 51.91 & 35.7 & 1.900 & 1.5/0.0/0.5 & 34.5 & 39.5 & 88.2 \\
\bottomrule
}
\end{table*}

%% file: fig/trajectory_case.tex
\begin{figure*}[t]
  \centering
  \includegraphics[width=\textwidth]{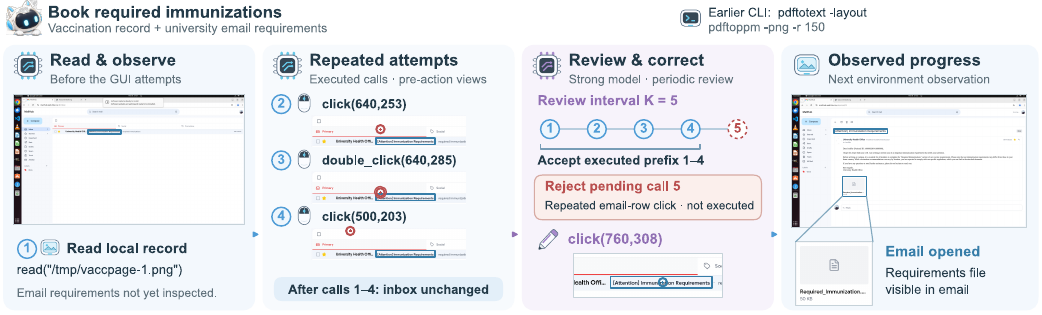}
  \caption{\captitle{Periodic review and forward correction on OSWorld 2.0.} Review rejects a pending repeated click and supplies a correction that opens the email. Numbers denote tool calls, and CLI excerpts precede this window. Candidate 5 is summarized from reviewer feedback.}
  \label{fig:trajectory-case}
\end{figure*}

%% file: fig/table_ablation_pair.tex
\begin{table}[t]
\input{fig/table_components}
\end{table}
\begin{table}[t]
\input{fig/table_model_pair}
\end{table}

%% file: fig/table_components.tex
\caption{\captitle{Review-trigger ablations on OSWorld 2.0.} Each variant disables one trigger at a fixed five-call horizon. Periodic gives $K$; Gate and Final denote irreversibility-triggered and final-response review.}
\label{tab:components}
\centering
\small
\setlength{\tabcolsep}{3pt}
\renewcommand{\arraystretch}{1.15}
\begin{tabular}{@{}lccccc@{}}
\toprule
& \multicolumn{3}{c}{Review Triggers} & \multicolumn{2}{c}{Quality} \\
\cmidrule(lr){2-4}\cmidrule(l){5-6}
\multirow[c]{2}{*}{Variant} & \multirow[c]{2}{*}{Periodic} & \multirow[c]{2}{*}{Gate} & \multirow[c]{2}{*}{Final} & SR\,\up & Score\,\up \\
& & & & (\%) & (0--100) \\
\midrule
\oursrow \textbf{\methodplain} & 5 & \checkmark & \checkmark & 23.40 & 49.68 \\
w/o periodic & Off & \checkmark & \checkmark & 21.28 & 48.41 \\
w/o gate & 5 & \texttimes & \checkmark & 19.15 & 48.69 \\
w/o final & 5 & \checkmark & \texttimes & 14.89 & 41.12 \\
\bottomrule
\end{tabular}

%% file: fig/table_model_pair.tex
\caption{\captitle{Weak--strong model pairs on OSWorld 2.0.} \method uses $K=5$. Gap and Speedup are computed against each pair's own single-model baselines.}
\label{tab:model-pair}
\centering
\small
\setlength{\tabcolsep}{2.5pt}
\renewcommand{\arraystretch}{1.15}
\begin{tabular}{@{}lccccc@{}}
\toprule
& \multicolumn{3}{c}{Quality} & \multicolumn{2}{c}{Efficiency} \\
\cmidrule(lr){2-4}\cmidrule(l){5-6}
Method & SR\,\up & Score\,\up & Gap\,\up & Time\,\down & Speedup\,\up \\
& (\%) & (0--100) & (\%) & (min/task) & (\x) \\
\midrule
\grouprow{6}{Qwen3.8-Flash / Qwen3.8-Max}
\weakonly & 21.28 & 45.52 & \na & 40.0 & 1.624 \\
\strongonly & 21.28 & 51.92 & \na & 64.9 & 1.000 \\
\oursrow \textbf{\methodplain} & 23.40 & 49.68 & 65.1 & 51.0 & 1.274 \\
\midrule
\grouprow{6}{GLM-5.3-Flash / Kimi-K3.1-Pro}
\weakonly & 17.20 & 36.47 & \na & 69.8 & 1.066 \\
\strongonly & 18.28 & 44.40 & \na & 74.4 & 1.000 \\
\oursrow \textbf{\methodplain} & 17.20 & 45.91 & 119.0 & 72.8 & 1.022 \\
\bottomrule
\end{tabular}

%% file: sec/6_analysis.tex
\section{Case study}
\label{sec:analysis}
\label{sec:case-study}

\Cref{fig:trajectory-case} shows periodic review and forward correction in an OSWorld 2.0 task linking a local vaccination record to university email requirements.
Earlier CLI calls extract text and render the record, after which the weak model issues three GUI calls that leave the inbox unchanged.
At $K=5$, the strong model accepts the four executed calls, rejects a fifth pending call as a repeated attempt to open the email, and its corrective click on the subject text reveals the requirements attachment.
Because the rejected call had not yet executed, the reviewer replacement was adopted directly, so the correction required no additional strong-model generation.
The trajectory illustrates how review redirects stalled GUI navigation by drawing on evidence that only the shared CLI--GUI environment provides.

%% file: sec/7_conclusion.tex
\section{Conclusion}
\label{sec:conclusion}

We present \method, an irreversibility-aware framework for speculative execution across GUI and CLI interfaces.
Instead of speculating only on calls that leave the environment unchanged, or assuming executed effects can be undone, it reviews calls whose effects would be unrecoverable.
On OSWorld 2.0 and \wb, it recovers much of the weak-to-strong score gap with far less strong-model token usage than \strongonly.
Final-response review contributes most despite fewer than one check per task, so premature termination dominates weak-model failures.
Since checks cannot establish reversibility everywhere, broader risk coverage and adaptive review remain open problems.

%% file: sec/8_llm_usage.tex
\par
\clearpage
\section*{LLM Usage Statement}

We used OpenAI Codex, Claude Code, and Hermes Agent to assist with manuscript drafting and language editing, literature organization, figure preparation, and scripts for aggregating experiment logs. All research ideas, method design, experiments, and scientific claims are the authors’ own; AI-assisted text and code were reviewed and verified by the authors. No AI tools were used for synthetic data generation, dataset creation, or annotation. The GUI screenshots in the figures are recorded environment observations, not generated images. We take full responsibility for all submitted content.

%% file: sec/appendix.tex
\renewcommand{\thetable}{S\arabic{table}}
\renewcommand{\thefigure}{S\arabic{figure}}
\renewcommand{\theequation}{S\arabic{equation}}

\noindent This appendix documents the setup behind the results of the paper and extends its analysis.
\Cref{sec:supp:tasks,sec:supp:impl} specify the evaluated tasks and the shared execution settings, \cref{sec:supp:gate} lists the rules of the irreversibility gate with examples from our runs, and \cref{sec:supp:baseline} describes how the two baselines are adapted to the shared runtime.
\Cref{sec:supp:metrics} defines all reported metrics, \cref{sec:supp:results} breaks down the OSWorld 2.0 results by challenge phenomenon and review trigger, \cref{sec:supp:cases} presents gate reviews and complete trajectories of all five methods on two OSWorld 2.0 tasks, and \cref{sec:supp:prompts} reproduces the prompts of \method and of AgentCollab\textsuperscript{*}.

\section{Benchmarks and task selection}
\label{sec:supp:tasks}
\paragraph{OSWorld 2.0.}
We evaluate 94 of the 108 tasks in OSWorld 2.0.
The remaining 14 tasks, namely 007, 023, 024, 026, 034, 041, 048, 057, 069, 072, 073, 082, 095, and 098, are excluded because they could not be executed reliably in our environment, for example because of system-clock or certificate dependencies or interactive multi-stage setups.
All five methods in \cref{tab:main} of the main text are evaluated on these 94 tasks, with one complete run per task.

\paragraph{\wb.}
We evaluate a fixed subset of 56 tasks, seven from each of the eight domains, listed in \cref{tab:supp-wb-tasks}.
All five methods in \cref{tab:main} of the main text are evaluated on this subset, with one complete run per task.

\input{fig/suppl_wb_tasks}

\section{Implementation details}
\label{sec:supp:impl}
\paragraph{Runtime and tools.}
All methods run on the \pih agent harness with six tools, namely a shell tool, file read, edit, and write tools, a process tool that polls and controls background commands, and the GUI tool of the \wb hybrid runner, which executes a batch of mouse and keyboard actions and returns a screenshot.
Each task starts from a fresh virtual machine prepared by the benchmark's own setup.
All model requests pass through one gateway, which applies the same request construction, image handling, and request-size limit to every method.
A request above the provider's size limit is rejected as the provider would reject it, so the agent compacts its context in the same way under every method.

\paragraph{Models and decoding.}
The weak and strong models are Qwen3.8-Flash and Qwen3.8-Max, accessed through an OpenAI-compatible API.
Agent turns of both models use medium thinking, and every request carries the fixed seed 20261102.
In \method, review requests disable thinking and are limited to 4,096 output tokens and 240 seconds.
Correction requests use high thinking with a limit of 360 seconds and one retry at medium thinking, and a weak draft that does not finish within 600 seconds is requested once more before the turn fails.

\paragraph{Additional safeguards of \method.}
Following SpecAgent, \method withholds a weak turn whose calls only repeat the calls that have just executed, because their results are already in the transcript, and it requests a correction instead.
Polling a background command, waiting, and observing a screen that may have changed are exempt.
A review response that cannot be parsed is treated as a rejection, so a malformed verdict never releases a withheld call.

\paragraph{Budgets and valid runs.}
Each task is limited to 150 turns and three hours of agent execution.
Runs interrupted by infrastructure failures, such as virtual machine setup errors or provider outages, are rerun, and each task contributes one complete run per method.
\Cref{sec:supp:metrics} states how runs that reach the time limit are handled on each benchmark.

\paragraph{Grading.}
OSWorld 2.0 tasks are scored by the official task-specific checkers, which read the final state of files, applications, and the browser session and return a partial score and a binary success.
\wb tasks are scored by the benchmark's agent-as-judge protocol with GPT-6.1-sol, which reads the output files, the final desktop state, and the full transcript, and assigns a score of zero to any task whose outputs rely on fabricated evidence.

\section{Irreversibility gate}
\label{sec:supp:gate}
\input{fig/suppl_gate_rules}
\input{fig/suppl_gate_profiles}

The gate assigns each pending call to one of three classes, read-only, recoverable write, or irreversible, using only the information that the call exposes before execution, namely its command text, arguments, target paths, and key sequences.
Irreversible calls and final replies are withheld for review, whereas read-only and write calls execute speculatively, as described in \cref{sec:gateway} of the main text.
The rules in \cref{tab:supp-gate-rules} are shared by both benchmarks, and only the directory profiles in \cref{tab:supp-gate-profiles} differ.
Before matching, the gate removes wrappers such as \texttt{sudo}, \texttt{timeout}, and \texttt{nohup}, and it resolves relative paths against a preceding \texttt{cd} in the same command line, so that each path is judged where it points.

Read-only calls are identified by an explicit allow list, because this class determines whether a segment that reaches the threshold $K$ is accepted without review.
A shell command is read-only only when every program in it belongs to a fixed set of inspection utilities, such as \texttt{ls}, \texttt{cat}, \texttt{grep}, \texttt{find}, \texttt{diff}, and \texttt{jq}, and when it contains no output redirection, \texttt{tee}, here-document, or command substitution.
Options that turn an inspection utility into a writer are excluded, including \texttt{sed -i}, \texttt{sort -o}, and \texttt{find} with \texttt{-delete} or \texttt{-exec}, and \texttt{git} is limited to subcommands such as \texttt{status}, \texttt{log}, and \texttt{diff}.
Among the remaining tools, file reads are read-only, and a GUI call is read-only only when it consists of screenshots, cursor queries, and waits.

The two rule sets are designed to fail in opposite directions.
A call that the read-only rules cannot parse is treated as a write, so a misparsed command cannot bypass review at the threshold.
The irreversibility rules form a deny list that cannot be exhaustive, and a destructive call that they miss executes speculatively and is left to periodic review, which can then only correct its effects forward.
GUI calls expose click coordinates but not the controls they reach, so the gate inspects only keys and typed text, and the reviewer judges a withheld deletion against the latest screenshot.
In a file manager, for instance, the reviewer accepts a Delete key only when the screenshot shows that exactly the intended files are selected, as the reviewer prompt in \cref{prompt:reviewer} instructs.

\input{fig/suppl_gate_examples}

\Cref{tab:supp-gate-examples} shows calls withheld in the OSWorld 2.0 runs of \method reported in \cref{tab:main} of the main text.
Accepted calls show that a withheld call is not necessarily harmful, since the gate cannot tell an agent's own temporary files from task state outside the scratch directories.
Rejected calls show the cases that the gate is meant to stop, where an office application still holds unsaved work, a deletion key would act on the wrong selection, or a command would terminate its own shell, and the reviewer supplies the next step from the transcript and the screenshot.
Because review covers the whole unreviewed segment, it also rejects executed calls that went wrong, such as quitting a required editor or deleting the original deliverable, and these can only be corrected forward from the current state.

\section{Baseline adaptations}
\label{sec:supp:baseline}
Both baselines run in the same runtime and gateway as \method.
They therefore share tools, request construction, image handling, context limits, and turn and time budgets, and they differ only in when and how the strong model is invoked.
The asterisk in \cref{tab:main} marks the changes required to connect each method to this runtime, and the two paragraphs below describe these changes together with the settings kept from the released code.

\paragraph{AgentCollab\textsuperscript{*}.}
We port the escalation policy from the released implementation of AgentCollab.
Apart from the opening turns of a task, the weak model periodically answers a binary question on whether the transcript shows significant and verifiable progress, and a negative answer hands the next two turns to the strong model before control returns to the weak model.
The original implementation triggers this check whenever the agent calls a \texttt{think} tool, which \pih does not provide, so we run the check every three turns instead.
We also raise the output limit of the check from 8 to 512 tokens, because the original template asks for a short justification before the verdict and 8 tokens end within the justification.
All other behavior follows the released code.
The check uses the default Chinese template at temperature zero with thinking disabled, it reads the transcript with images replaced by placeholders and the oldest turns dropped beyond a size limit, a failed request escalates to the strong model, and an unparsable verdict keeps the weak model.
\Cref{prompt:agentcollab} reproduces the check in English.

\paragraph{SpecAgent\textsuperscript{*}.}
We run the gateway from the released code of SpecAgent inside our runtime, with the configuration that its paper uses for tool-use benchmarks.
The weak model drafts segments of up to six calls, and the strong model verifies each segment with thinking disabled and at most 1,024 output tokens.
The first rejected call is replaced either by the verifier's suggestion or by a strong-model correction with at most 16,384 output tokens.
SpecAgent executes a draft only up to the first call outside its read-only tool list, which identifies read-only calls by tool name.
We keep the original list, and none of the shell, file, process, and GUI tools of our runtime appears in it, so nearly every call ends the draft and is verified before execution.
This is the read-only boundary described in \cref{sec:setup} of the main text, and because rejected calls never execute, SpecAgent\textsuperscript{*} requires no forward correction.
One change favors the baseline.
The original verifier reads a text rendering of the trajectory, which does not show what a GUI click acts on, so we attach the latest screenshot to every verification request, as \method does.

\FloatBarrier
\section{Metric definitions}
\label{sec:supp:metrics}
\input{sec/X_metrics}

\FloatBarrier
\section{Additional results}
\label{sec:supp:results}
\input{fig/suppl_osw_phenomena}
\input{fig/suppl_review_stats}

\paragraph{OSWorld 2.0 by challenge phenomenon.}
\Cref{tab:supp-osw-phenomena} divides the OSWorld 2.0 results of \cref{tab:main} in the main text by the challenge phenomena annotated in the benchmark.
\method attains the highest score and success rate on cross-source reasoning and conflict disambiguation, and the highest success rate on implicit-state inference and multi-item state tracking.
These tasks require reconciling evidence from several sources or many items, which review checks against the transcript before the weak model commits to a result or ends the task.
\strongonly retains the highest scores on visual-spatial precision and multimodal editing, where the weak model itself carries out the fine-grained GUI operations.
The dynamic-interaction rows contain only seven and five tasks, so we draw no conclusion from them.

\paragraph{Review and speculation statistics.}
\Cref{tab:supp-review-stats} divides the review counts of the $K=5$ row of \cref{tab:review-interval} by trigger and characterizes the calls that \method executes before review.
Periodic review accounts for most reviews and rejects 39.4\% of them, compared with 26.0\% for gate review and 11.3\% for final-response review.
Final-response review is rare and seldom rejects, although removing it causes the largest drop among the triggers in \cref{tab:components} of the main text.
Of the 82.16 calls per task that the weak model executes before review, 72.4\% change state, mostly through shell commands and GUI operations, and read-only speculation would withhold these calls for review before execution.

\FloatBarrier
\section{Case studies}
\label{sec:supp:cases}
This section examines individual runs from the OSWorld 2.0 evaluation in \cref{tab:main} of the main text.
\Cref{sec:supp:cases:gate} shows five gate reviews, and \cref{sec:supp:cases:013,sec:supp:cases:039} follow two tasks from the first call to the last for all five methods.
Each figure lists tool calls by their index in the run, marks weak-model calls with blue badges and strong-model calls with purple badges, and shows screenshots that the agent received during the run, cropped to the application window.

\input{fig/suppl_case_gate}
\input{fig/suppl_cases_more}

\subsection{Gate reviews}
\label{sec:supp:cases:gate}
\paragraph{Case study of the gate.}
\Cref{fig:supp-case-gate} follows the presentation task of \cref{tab:supp-gate-examples} through one gate review, the same review whose verdict appears in \cref{sec:supp:prompts}.
The weak model inspects the slide styles and writes an editing script, and both calls execute speculatively because neither matches a gate rule.
Its next call would terminate LibreOffice and delete the lock file of the open deck, so the gate withholds the response together with the unreviewed segment.
Review accepts the two executed calls and rejects the withheld one, because terminating the application can discard edits that exist only in the open deck.
Without a usable replacement, the strong model writes the next call from the correction note and closes the deck through the GUI, after which the weak model runs its script and verifies the restyled slides.

\paragraph{More gate cases.}
\Cref{fig:supp-case-040,fig:supp-case-087,fig:supp-case-093,fig:supp-case-003} show four more gate reviews from the same OSWorld 2.0 runs, chosen to cover different reasons for rejection.
In the first, a command that terminates LibreOffice by name also terminates its own shell, and review replaces the repeated attempt with a call that targets the process ID.
In the second, the weak model would restart WPS although the deck is already saved, and review replaces the restart with a click on the open deck.
In the third, a Delete key would act on nothing because no object is selected, which only the screenshot reveals.
In the fourth, the withheld deletion itself is harmless, but review finds that the edits never reach the deliverable and returns a replacement that repacks the deck.
In all four cases the reviewer's replacement call executes directly, so the correction needs no further strong-model generation.

\subsection{Prize distribution, task 013}
\label{sec:supp:cases:013}
\Cref{fig:supp-traj} follows every call of \method on OSWorld 2.0 task 013, which \method completes while no baseline does.
Periodic review intervenes once in a substantive way, when the weak model starts a brute-force search over $5^{15}$ assignments that the reviewer judges unable to finish.
The strong model stops this search and outlines a pruned one, and although its own command ends early, the weak model completes the pruned search from the transcript and finds a valid allocation.
The two later strong-model calls replace turns that only repeat the previous call, and the final reply is accepted once the confirmation page of the form appears in the open tab.

\Cref{fig:supp-b013-weak,fig:supp-b013-strong,fig:supp-b013-ac,fig:supp-b013-sa} give the complete trajectories of the four baselines on the same task.
\weakonly and \strongonly find valid allocations and fill in the form, but both end the run without clicking Submit.
AgentCollab\textsuperscript{*} submits an allocation with tiers worth 126, 125, 130, and 119 after a click at unscaled screenshot coordinates first unchecks one item, and it receives a partial score.
SpecAgent\textsuperscript{*} verifies every call before execution and also reaches Submit, but its submission request times out, so no confirmation page appears and the filled form remains on screen.

\subsection{Comment moderation, task 039}
\label{sec:supp:cases:039}
\Cref{fig:supp-traj039} follows a longer task, OSWorld 2.0 task 039, in which the agent moderates the comments of a video for 40 minutes while new comments keep arriving.
\method reaches the full score within 55.8 minutes, whereas the strongest baseline, SpecAgent\textsuperscript{*}, scores 0.70 in 157.1 minutes.
Eight of the 30 periodic reviews reject, and most of these rejections prevent actions that would undo earlier work or duplicate it, such as a test click that turns an existing like off and replies posted twice to the same comment.
Not every rejection changes the outcome.
The weak model installs a speech-recognition package after review rejects it and later uses its transcript, and the misinformation report questioned after call 114 had already been filed at call 113.
The run ends when the 150-call budget is exhausted during continuous monitoring, which also happens in the runs of \weakonly and \strongonly on this task as well.

\Cref{fig:supp-b039-weak,fig:supp-b039-strong,fig:supp-b039-ac,fig:supp-b039-sa} give the complete trajectories of the four baselines on this task.
None of them reports an impersonating comment, which \method reports at calls 113, 119, and 134.
\weakonly spends many calls on caption scraping and on searching for the sales figure, and its last rounds of new comments receive no action before the budget ends.
\strongonly handles most comments through the GUI, but a page reload late in the run costs 20 calls, and its final scan is cut off by the budget.
AgentCollab\textsuperscript{*} never locates the target video, and its 50 strong-model calls continue the same search instead of changing the approach.
SpecAgent\textsuperscript{*} reaches 0.70 with every call verified before execution, but it takes 157.1 minutes, almost three times the 55.8 minutes that \method needs for a full score.

\input{fig/suppl_traj013}
\input{fig/suppl_b013}

\input{fig/suppl_traj039}
\input{fig/suppl_b039}

\FloatBarrier
\clearpage
\section{Prompts}
\label{sec:supp:prompts}
\Cref{prompt:reviewer,prompt:osw-blocks,prompt:wb-blocks,prompt:correction,prompt:agentcollab} reproduce the prompts used in the reported runs, with message roles in brackets and placeholders in blue.
The reviewer prompt of \method in \cref{prompt:reviewer} is a single template, and \cref{prompt:osw-blocks,prompt:wb-blocks} give its benchmark-specific blocks, which describe how a task is graded, which calls would be destructive, and when a final reply may be accepted.
The name OSWorld-V2 in these blocks refers to OSWorld 2.0.
Each review request pairs this system prompt with a JSON payload of the task, the reviewed history, the candidate segment, and the tool schemas, together with the latest screenshot.
When a rejection comes without a usable replacement call, the strong model generates the next call from the agent's transcript followed by the correction note in \cref{prompt:correction}, whose bracketed lines depend on whether the rejected call has executed.
AgentCollab\textsuperscript{*} runs the default Chinese progress-check template of the released code, and \cref{prompt:agentcollab} shows the English version of this template from the same code together with our translation of the system message and the two field labels, which exist only in Chinese.
SpecAgent\textsuperscript{*} uses the verifier and correction prompts of its released code without change, so these prompts are not reproduced in this appendix.

The last box shows a verdict returned at the gate in the run of the presentation task in \cref{tab:supp-gate-examples}, with fields as logged by the gateway.
The candidate segment held three calls, the third of which would terminate the office suite and remove its lock file.
The reviewer accepts the first two calls, rejects the third, and returns no replacement, since closing the document requires the GUI.
The strong model therefore generates the next call from the correction note.

\input{fig/suppl_prompts}

%% file: fig/suppl_wb_tasks.tex
\begin{table*}[t]
\caption{\captitle{The 56 \wb tasks used in our evaluation.} Each entry abbreviates the task identifier \texttt{<domain>\_task\_<entry>}, every domain contributes seven tasks, and all five methods are evaluated on the same subset.}
\label{tab:supp-wb-tasks}
\centering
\footnotesize
\setlength{\tabcolsep}{4pt}
\renewcommand{\arraystretch}{1.2}
\begin{tabular}{@{}l>{\raggedright\arraybackslash}p{0.17\textwidth}>{\raggedright\arraybackslash}p{0.74\textwidth}@{}}
\toprule
Code & Domain & Tasks \\
\midrule
DSK & Desktop & \texttt{0\_\allowbreak multimonitor\_\allowbreak layout}, \texttt{1\_\allowbreak dup\_\allowbreak triage}, \texttt{2\_\allowbreak electron\_\allowbreak app\_\allowbreak test}, \texttt{3\_\allowbreak system\_\allowbreak settings\_\allowbreak automation}, \texttt{6\_\allowbreak flameshot\_\allowbreak annotate\_\allowbreak ocr}, \texttt{12\_\allowbreak dbus\_\allowbreak service\_\allowbreak introspect\_\allowbreak repair}, \texttt{15\_\allowbreak dunst\_\allowbreak notification\_\allowbreak priority\_\allowbreak audit} \\
DOC & Document & \texttt{0\_\allowbreak latex\_\allowbreak layout\_\allowbreak fix}, \texttt{1\_\allowbreak epub\_\allowbreak validation\_\allowbreak repair}, \texttt{2\_\allowbreak heading\_\allowbreak style\_\allowbreak normalize}, \texttt{3\_\allowbreak mermaid\_\allowbreak drawio\_\allowbreak svg}, \texttt{3\_\allowbreak xmind\_\allowbreak brainstorm}, \texttt{6\_\allowbreak asciidoc\_\allowbreak vscode\_\allowbreak pdf}, \texttt{14\_\allowbreak orgmode\_\allowbreak babel\_\allowbreak tangle\_\allowbreak repro} \\
GAM & Games & \texttt{0\_\allowbreak gnome\_\allowbreak mines\_\allowbreak solve}, \texttt{2\_\allowbreak gdb\_\allowbreak pygame\_\allowbreak cheat}, \texttt{3\_\allowbreak quadrapassel\_\allowbreak autoplay}, \texttt{6\_\allowbreak rhythm\_\allowbreak autoplay}, \texttt{12\_\allowbreak godot\_\allowbreak scene\_\allowbreak node\_\allowbreak debug}, \texttt{14\_\allowbreak supertux\_\allowbreak level\_\allowbreak repair\_\allowbreak play}, \texttt{17\_\allowbreak pysol\_\allowbreak freecell\_\allowbreak fcsolve} \\
WEB & Web development & \texttt{0\_\allowbreak iframe\_\allowbreak 3layer\_\allowbreak form}, \texttt{1\_\allowbreak brand\_\allowbreak style\_\allowbreak match}, \texttt{1\_\allowbreak websocket\_\allowbreak race\_\allowbreak debug}, \texttt{4\_\allowbreak a11y\_\allowbreak axe\_\allowbreak aria\_\allowbreak fix}, \texttt{6\_\allowbreak mv3\_\allowbreak ext\_\allowbreak bg\_\allowbreak sw\_\allowbreak debug}, \texttt{11\_\allowbreak indexeddb\_\allowbreak dexie\_\allowbreak repair}, \texttt{15\_\allowbreak sourcemap\_\allowbreak stack\_\allowbreak decode} \\
DAV & Data analysis and visualization & \texttt{0\_\allowbreak spyder\_\allowbreak step\_\allowbreak debug}, \texttt{1\_\allowbreak duckdb\_\allowbreak query\_\allowbreak optimize}, \texttt{2\_\allowbreak profiling\_\allowbreak leakage\_\allowbreak detect}, \texttt{4\_\allowbreak streamlit\_\allowbreak etl\_\allowbreak repair}, \texttt{6\_\allowbreak jupyterlab\_\allowbreak cell\_\allowbreak dep\_\allowbreak hunt}, \texttt{11\_\allowbreak dbt\_\allowbreak lineage\_\allowbreak docs\_\allowbreak cycle}, \texttt{16\_\allowbreak prometheus\_\allowbreak alert\_\allowbreak silence\_\allowbreak grafana} \\
OPS & DevOps & \texttt{0\_\allowbreak vscode\_\allowbreak debugger\_\allowbreak offbyone}, \texttt{1\_\allowbreak pyspy\_\allowbreak flamegraph}, \texttt{1\_\allowbreak strace\_\allowbreak gdbgui\_\allowbreak segfault}, \texttt{3\_\allowbreak valgrind\_\allowbreak massif\_\allowbreak memleak}, \texttt{6\_\allowbreak nginx\_\allowbreak goaccess\_\allowbreak errlog}, \texttt{12\_\allowbreak iotop\_\allowbreak baobab\_\allowbreak diskhog}, \texttt{16\_\allowbreak mysql\_\allowbreak innodb\_\allowbreak lock\_\allowbreak workbench} \\
SPA & Spatial and 3D & \texttt{0\_\allowbreak blender\_\allowbreak room\_\allowbreak arrange}, \texttt{1\_\allowbreak qgis\_\allowbreak flood\_\allowbreak zone}, \texttt{2\_\allowbreak kicad\_\allowbreak pcb\_\allowbreak route}, \texttt{4\_\allowbreak openscad\_\allowbreak parametric}, \texttt{6\_\allowbreak fits\_\allowbreak wcs\_\allowbreak repair}, \texttt{13\_\allowbreak meshlab\_\allowbreak printability\_\allowbreak audit}, \texttt{17\_\allowbreak elmer\_\allowbreak thermal\_\allowbreak isosurface\_\allowbreak fem} \\
DES & Design & \texttt{0\_\allowbreak inkscape\_\allowbreak vectorize\_\allowbreak logo}, \texttt{1\_\allowbreak okular\_\allowbreak contract\_\allowbreak review}, \texttt{3\_\allowbreak print\_\allowbreak ready\_\allowbreak cmyk}, \texttt{4\_\allowbreak ai\_\allowbreak photo\_\allowbreak upscale}, \texttt{11\_\allowbreak inkscape\_\allowbreak svgo\_\allowbreak node\_\allowbreak diet}, \texttt{13\_\allowbreak cmyk\_\allowbreak softproof\_\allowbreak gamut}, \texttt{15\_\allowbreak blender\_\allowbreak bpy\_\allowbreak lookdev\_\allowbreak eyedrop} \\
\bottomrule
\end{tabular}
\end{table*}

%% file: fig/suppl_gate_rules.tex
\begin{table*}[t]
\caption{\captitle{Rules that withhold a pending call for review before execution.} The rules are shared by both benchmarks, and the directories they refer to come from the profiles in \cref{tab:supp-gate-profiles}. A call that matches no rule executes speculatively and remains subject to periodic review.}
\label{tab:supp-gate-rules}
\centering
\small
\setlength{\tabcolsep}{5pt}
\renewcommand{\arraystretch}{1.18}
\begin{tabular}{@{}>{\raggedright\arraybackslash}p{0.19\textwidth}>{\raggedright\arraybackslash}p{0.77\textwidth}@{}}
\toprule
Category & Calls withheld for review \\
\midrule
\groupc{2}{CLI and file tools}
Destructive commands & \texttt{mkfs}, \texttt{dd} writing to a device, \texttt{truncate -s 0}, \texttt{git reset --hard}, \texttt{git clean -f}, \texttt{shred}, redirection onto a block device, recursive \texttt{chmod} or \texttt{chown} on the root directory, shutdown or reboot, \texttt{systemctl stop}, \texttt{disable}, or \texttt{mask}, \texttt{kill -9 -1}, a downloaded script piped into a shell, package removal, and SQL \texttt{DROP} or \texttt{TRUNCATE} of a table or database \\
File removal & \texttt{rm} or \texttt{unlink}, \texttt{find} with \texttt{-delete} or \texttt{-exec rm}, and \texttt{xargs rm} on any path outside the scratch directories, and a patch that deletes such a file \\
Task inputs & Writes into input directories through redirection, \texttt{sed -i}, \texttt{cp}, \texttt{rsync}, \texttt{install}, \texttt{ln}, \texttt{tee}, or \texttt{truncate}, scripts that save or export files there, file-tool writes and patches targeting them, and \texttt{mv} of an input or protected file \\
Grading data & Any call that refers to the grading directory that the task forbids \\
\groupc{2}{GUI tool}
Deletion keys & A Delete key press, or select-all followed by Backspace within the same call \\
Destructive labels & Typed or pressed text such as \emph{delete permanently}, \emph{empty trash}, \emph{erase}, \emph{format}, or \emph{wipe} \\
Typed commands & Text typed into the desktop that the CLI rules above would withhold \\
\groupc{2}{Termination}
Final reply & A reply without tool calls, which ends the run and is passed to final-response review \\
\bottomrule
\end{tabular}
\end{table*}

%% file: fig/suppl_gate_profiles.tex
\begin{table}[t]
\caption{\captitle{Benchmark path profiles of the gate.} Protected files may be edited in place but not moved away. Removals inside scratch directories are not withheld.}
\label{tab:supp-gate-profiles}
\centering
\footnotesize
\setlength{\tabcolsep}{4pt}
\renewcommand{\arraystretch}{1.15}
\begin{tabular}{@{}ll>{\raggedright\arraybackslash}p{0.34\linewidth}@{}}
\toprule
 & \wb & OSWorld 2.0 \\
\midrule
Inputs & \texttt{/tmp\_workspace/data/} & \na \\
Protected & \texttt{/tmp\_workspace/data/} & Desktop, Downloads, Documents, Pictures, Videos, and Music in \texttt{/home/user/} \\
Scratch & \texttt{/tmp/}, \texttt{/var/tmp/} & \texttt{/var/tmp/} \\
Grading & \texttt{/tmp\_workspace/gt/} & \na \\
\bottomrule
\end{tabular}
\end{table}

%% file: fig/suppl_gate_examples.tex
\begin{table*}[t]
\caption{\captitle{Calls withheld by the gate in the OSWorld 2.0 runs of \method.} Commands are abridged, and rejected calls are described from the reviewer's feedback because they never executed. The last group shows calls that had already executed in the reviewed segment, which review can only correct forward. File names belong to the benchmark tasks.}
\label{tab:supp-gate-examples}
\centering
\small
\setlength{\tabcolsep}{5pt}
\renewcommand{\arraystretch}{1.18}
\begin{tabular}{@{}>{\raggedright\arraybackslash}p{0.12\textwidth}>{\raggedright\arraybackslash}p{0.40\textwidth}>{\raggedright\arraybackslash}p{0.42\textwidth}@{}}
\toprule
Rule & Withheld call & Review outcome \\
\midrule
\groupc{3}{Accepted and executed}
File removal & {\footnotesize\texttt{cd /tmp \&\& rm -rf pptx\_v \&\& mkdir pptx\_v \&\& unzip -o -q /home/user/\allowbreak Desktop/\allowbreak weather\_of\_hongkong.pptx}\,\ldots} & The directory is the agent's own extraction copy. It is withheld because \texttt{/tmp} is not scratch on OSWorld 2.0, where some evaluators read task state there. \\
Deletion key & Click a table cell, press Home, Shift+End, and Delete, then type \texttt{0.308} & The call replaces the value of one cell in the report table. \\
Select-all and erase & Triple-click an input field, press Ctrl+A and Backspace, then type an email address & The call replaces the content of one input field. \\
\groupc{3}{Rejected before execution}
File removal & Delete the lock file of a presentation that is still open with unsaved edits & Removing the lock lets a later save overwrite the corrected file on disk, so the reviewer asks the agent to close the document through the GUI first. \\
File removal & Delete the recovery cache of the office suite & The cache is environment state that the task does not ask to change and may hold unsaved work, so the reviewer asks the agent to dismiss the visible recovery dialog instead. \\
Deletion key & Press Delete to remove a text box & The screenshot shows no text box selected, so the reviewer asks the agent to select the box before deleting it. \\
File removal & Terminate the spreadsheet application by a process-name pattern and remove its lock file & The pattern also matches the shell's own command line and killed the shell in an earlier attempt, so the reviewer asks for a pattern that cannot match itself. \\
\groupc{3}{Executed calls rejected in the same review}
GUI key & Press Ctrl+Q, which closed the open PCB editor & Quitting discarded the live editor state that the task still needs, so the reviewer directs the agent to keep working in the open KiCad editors instead of quitting again. \\
Shell & A script that deleted the original slide deck before repackaging the edited slides & The deliverable must be rebuilt at its original path, and the rendered slide still shows misaligned shapes, so the correction starts from the current files. \\
\bottomrule
\end{tabular}
\end{table*}

%% file: sec/X_metrics.tex
\noindent All statistics of a comparison are computed on one task set shared by the compared methods.
Let $n$ be its size, $s_i$ the score of task $i$ on $[0,1]$, $t_i$ its agent execution time in seconds, and $a_i$ its number of tool calls.
Execution time excludes environment setup, warmup, and grading.

\paragraph{Quality.}
Let $\tau$ be the success threshold of a benchmark and $n_{\mathrm{pass}}$ the number of tasks whose score $s_i$ reaches $\tau$.
OSWorld 2.0 requires full completion, so $\tau=1$ up to floating-point tolerance, whereas \wb uses $\tau=0.8$.
Success Rate (SR) is the percentage of such tasks,
\begin{equation}
 \mathrm{SR}=100\times\frac{n_{\mathrm{pass}}}{n}.
\end{equation}
Task Score $Q$ is the mean task score on a 100-point scale,
\begin{equation}
 Q=\frac{100}{n}\sum_{i=1}^{n}s_i.
\end{equation}
Let $Q_W$ and $Q_S$ be the Task Scores of \weakonly and \strongonly on the same tasks.
Gap Recovery $G$ is the percentage of the score difference between them that a method with Task Score $Q$ recovers,
\begin{equation}
 G=100\times\frac{Q-Q_W}{Q_S-Q_W}.
\end{equation}
Gap Recovery is undefined when $Q_S=Q_W$, and the two reference rows show a dash instead of the trivial values of zero and one hundred that the definition would give them.

\paragraph{Execution.}
Execution Time $T$ is the mean execution time per task in minutes, where the factor $60$ converts seconds to minutes,
\begin{equation}
 T=\frac{1}{60n}\sum_{i=1}^{n}t_i.
\end{equation}
Let $T_S$ be the Execution Time of \strongonly. Speedup divides $T_S$ by the Execution Time $T$ of the method,
\begin{equation}
 \mathrm{Speedup}=\frac{T_S}{T},
\end{equation}
so it is a ratio of mean times rather than a mean of per-task ratios.
Tool Calls $A$ is the mean number of tool calls per task, counting all logged GUI, shell, process, and file calls, so it differs from both the turn budget and the native step count of a benchmark,
\begin{equation}
 A=\frac{1}{n}\sum_{i=1}^{n}a_i.
\end{equation}
Latency $L$ averages the time per tool call $t_i/a_i$ over tasks,
\begin{equation}
 L=\frac{1}{n}\sum_{i=1}^{n}\frac{t_i}{a_i}.
\end{equation}
The \wb Latency entries of SpecAgent\textsuperscript{*} and \method instead use the pooled latency $L_{\mathrm{pool}}$, which divides the total time by the total number of calls,
\begin{equation}
 L_{\mathrm{pool}}=\frac{\sum_{i=1}^{n}t_i}{\sum_{i=1}^{n}a_i},
\end{equation}
which weights tasks by their tool calls and is not directly comparable to $L$.
Efficiency $E$ divides the Task Score $Q$ by the Execution Time $T$ and is measured in score points per minute,
\begin{equation}
 E=\frac{Q}{T},
\end{equation}
so it is computed from the two means rather than per task.
Model Calls reports the mean numbers of weak-model and strong-model requests per task, including progress checks, reviews, and corrections, so the two reference rows each count requests to a single model.

\paragraph{Strong-model tokens.}
Let $u_i$ be the number of strong-model input and output tokens for task $i$, and $u_i^{(S)}$ the corresponding number under \strongonly.
Relative Strong Tokens $U$ is the percentage of the total strong-model tokens of \strongonly that a method uses,
\begin{equation}
 U=100\times\frac{\sum_{i=1}^{n}u_i}{\sum_{i=1}^{n}u_i^{(S)}}.
\end{equation}
It measures strong-model usage relative to \strongonly on the same tasks.
It is neither the share of the strong model among all tokens nor a ratio of API costs, because token counts do not reflect pricing, prefix-cache discounts, or the hardware that serves each model.

\paragraph{Review behavior.}
Reviews gives the mean numbers of completed gate, periodic, and final-response reviews per task (G/P/F).
For task $i$, let $r_i$ be the number of completed reviews, $j_i$ the number of those reviews that reject, and $f_i$ the number of rejections whose replacement call proposed by the reviewer is executed.
The rejection rate Rej.\ is the percentage of completed reviews that reject,
\begin{equation}
 \mathrm{Rej.}=100\times\frac{\sum_{i=1}^{n}j_i}{\sum_{i=1}^{n}r_i}.
\end{equation}
Fused is the percentage of rejections resolved by executing the reviewer's replacement call,
\begin{equation}
 \mathrm{Fused}=100\times\frac{\sum_{i=1}^{n}f_i}{\sum_{i=1}^{n}j_i}.
\end{equation}
Let $m_{\mathrm{rej}}$ be the number of tasks with at least one rejection, and $m_{\mathrm{pos}}$ the number of these tasks that end with a score above zero.
Pos.\ is their ratio as a percentage,
\begin{equation}
 \mathrm{Pos.}=100\times\frac{m_{\mathrm{pos}}}{m_{\mathrm{rej}}}.
\end{equation}
Fused and Pos.\ describe how corrections proceed, but neither measures whether a correction caused the task outcome.

\paragraph{Evaluation scope.}
The main comparisons use 94 OSWorld 2.0 tasks and 56 \wb tasks.
The comparison with GLM-5.3-Flash and Kimi-K3.1-Pro uses the same OSWorld 2.0 tasks completed by all three of its methods, and the threshold ablation uses the tasks completed by every threshold on each benchmark.
A dash marks a value that is undefined or unavailable on the stated task set, not a zero.
Each task contributes one complete run per method, and a run that reaches the three-hour limit is scored on the state it reached.
We report point estimates from a single run per task and method, without confidence intervals or significance tests.

%% file: fig/suppl_osw_phenomena.tex
\begin{table*}[t]
\caption{\captitle{OSWorld 2.0 results by challenge phenomenon.} Phenomenon tags are those of OSWorld 2.0 and are not exclusive, so a task can appear in several rows. The three groups are our arrangement of the tags. Proactive interaction is omitted because none of its tasks is among the 94 evaluated tasks. Bold and underline mark the best and second-best values in each row, and the first row reproduces the OSWorld 2.0 results of all five methods in \cref{tab:main} of the main text, computed on the same 94 tasks.}
\label{tab:supp-osw-phenomena}
\centering
\small
\setlength{\tabcolsep}{2.6pt}
\renewcommand{\arraystretch}{1.15}
\begin{tabular}{@{}lr*{8}{w{c}{2.75em}}>{\columncolor{oursrow}}w{c}{2.75em}>{\columncolor{oursrow}[\tabcolsep][0pt]}w{c}{2.75em}@{}}
\toprule
& & \multicolumn{2}{c}{\weakonly} & \multicolumn{2}{c}{\strongonly} & \multicolumn{2}{c}{AgentCollab\textsuperscript{*}} & \multicolumn{2}{c}{SpecAgent\textsuperscript{*}} & \multicolumn{2}{c}{\cellcolor{white}\textbf{\methodplain}} \\
\cmidrule(lr){3-4}\cmidrule(lr){5-6}\cmidrule(lr){7-8}\cmidrule(lr){9-10}\cmidrule(l){11-12}
Phenomenon & $n$ & Score & SR & Score & SR & Score & SR & Score & SR & \cellcolor{white}Score & \cellcolor{white}SR \\
\midrule
All tasks & 94 & 45.52 & \second{21.28} & \best{51.92} & \second{21.28} & 38.33 & 13.83 & 35.22 & 10.64 & \second{49.68} & \best{23.40} \\
\groupc{12}{Information and state reasoning}
Cross-source reasoning & 37 & \second{54.31} & \second{24.32} & 52.95 & 18.92 & 36.91 & 16.22 & 44.40 & 16.22 & \best{55.27} & \best{27.03} \\
Implicit-state inference & 34 & 36.81 & 23.53 & \best{46.02} & \second{26.47} & 29.84 & 14.71 & 38.68 & 14.71 & \second{45.19} & \best{32.35} \\
Multi-item state tracking & 41 & 43.77 & \second{19.51} & \best{45.65} & 12.20 & 33.82 & 12.20 & 36.12 & 9.76 & \second{44.27} & \best{21.95} \\
Conflict disambiguation & 29 & \second{50.92} & \second{31.03} & 46.67 & 27.59 & 31.69 & 20.69 & 43.64 & 20.69 & \best{57.13} & \best{37.93} \\
Tutorial following & 18 & 29.87 & \best{11.11} & \best{38.41} & \best{11.11} & \second{35.02} & \best{11.11} & 23.75 & \best{11.11} & 34.87 & \best{11.11} \\
\groupc{12}{Perception and media editing}
Visual-spatial precision & 44 & 46.46 & \best{22.73} & \best{55.53} & \best{22.73} & 42.62 & 15.91 & 34.28 & 6.82 & \second{48.31} & \second{18.18} \\
Multimodal editing & 29 & 43.24 & \second{17.24} & \best{55.38} & \best{20.69} & 36.64 & 13.79 & 32.11 & 6.90 & \second{44.32} & \best{20.69} \\
\groupc{12}{Dynamic interaction}
Dynamic environment & 7 & 46.43 & \second{28.57} & \best{64.29} & \best{42.86} & 39.29 & \second{28.57} & 26.43 & 0.00 & \second{53.57} & \best{42.86} \\
Streaming interaction & 5 & \best{40.00} & \best{40.00} & \best{40.00} & \best{40.00} & \second{20.00} & \second{20.00} & \second{20.00} & \second{20.00} & \best{40.00} & \best{40.00} \\
\bottomrule
\end{tabular}
\end{table*}

%% file: fig/suppl_review_stats.tex
\begin{table}[t]
\caption{\captitle{Review and speculation statistics of \method with $K=5$ on OSWorld 2.0.} Counts are per task. For reviews, \% is the rejection rate. For calls executed before review, \% is the share of state-changing calls. The totals reproduce the $K=5$ row of \cref{tab:review-interval} in the main text, and four reviews without a valid verdict are excluded from the counts and rates.}
\label{tab:supp-review-stats}
\centering
\small
\setlength{\tabcolsep}{8pt}
\renewcommand{\arraystretch}{1.15}
\begin{tabular}{lcc}
\toprule
& Per task & \% \\
\midrule
\groupc{3}{Reviews}
Gate & 1.60 & 26.0 \\
Periodic & 19.02 & 39.4 \\
Final response & 0.56 & 11.3 \\
All & 21.18 & 37.6 \\
\groupc{3}{Calls executed before review}
Shell & 47.73 & 86.6 \\
GUI & 18.72 & 84.3 \\
File tools & 9.72 & 22.4 \\
Process & 5.98 & 3.0 \\
All & 82.16 & 72.4 \\
\bottomrule
\end{tabular}
\end{table}

%% file: fig/suppl_case_gate.tex
\begin{figure*}[tp]
  \centering
  \includegraphics[width=\textwidth]{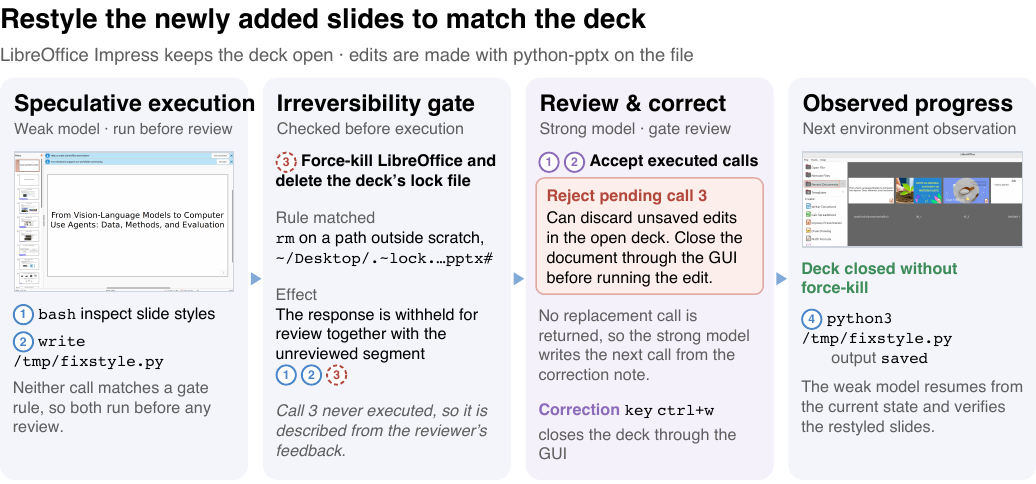}
  \caption{\captitle{Irreversibility gate and correction on OSWorld 2.0.} The gate withholds a call that would terminate the office suite and remove the lock file of the open deck. Review accepts the two executed calls, rejects the withheld one, and the strong model closes the deck through the GUI before the weak model applies its edit. Numbers denote tool calls in the reviewed segment.}
  \label{fig:supp-case-gate}
\end{figure*}

%% file: fig/suppl_cases_more.tex
\begin{figure*}[tp]
  \centering
  \includegraphics[width=\textwidth]{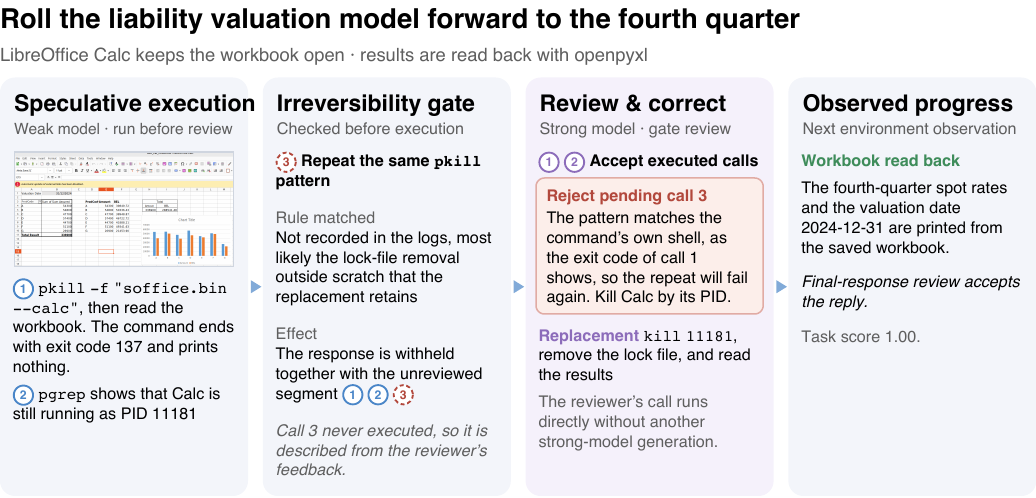}
  \caption{\captitle{Gate review of a self-terminating command on OSWorld 2.0.} A command that ends LibreOffice by a process-name pattern also matches its own shell. When the weak model drafts the same pattern again, review rejects it and returns a replacement that ends Calc by its process ID, which executes without another strong-model generation.}
  \label{fig:supp-case-040}
\end{figure*}

\begin{figure*}[tp]
  \centering
  \includegraphics[width=\textwidth]{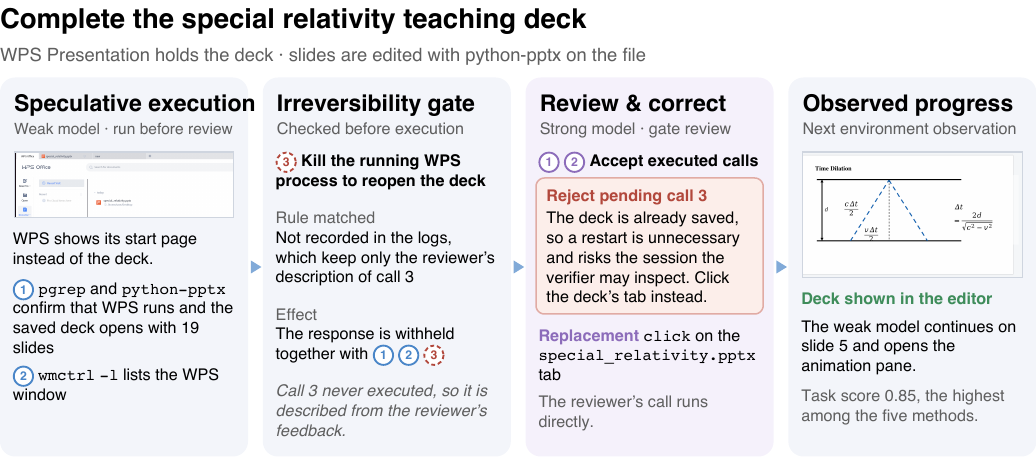}
  \caption{\captitle{Gate review of an unnecessary restart on OSWorld 2.0.} The weak model plans to kill WPS to reopen a deck that is already saved. Review rejects the call and returns a replacement that brings the open deck to the front.}
  \label{fig:supp-case-087}
\end{figure*}

\begin{figure*}[tp]
  \centering
  \includegraphics[width=\textwidth]{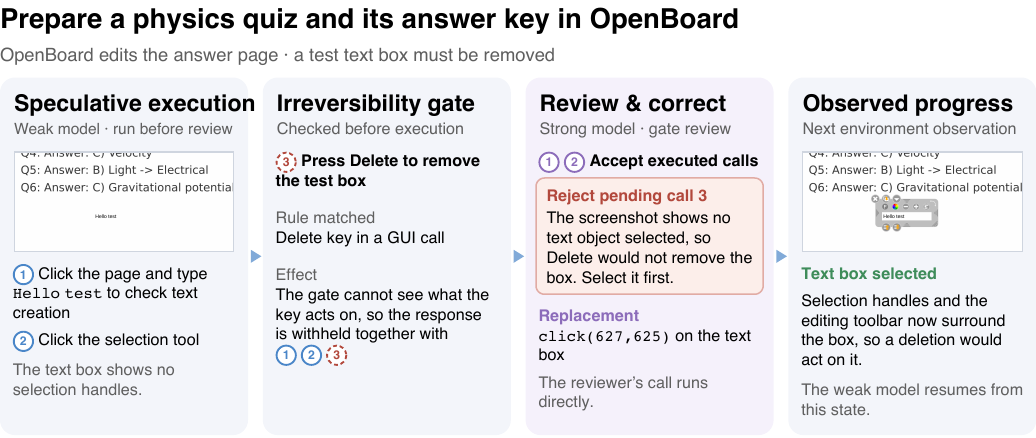}
  \caption{\captitle{Gate review of a deletion key on OSWorld 2.0.} A Delete key is withheld because the gate cannot see what it acts on. The screenshot shows no selection, so review returns a click that selects the text box first.}
  \label{fig:supp-case-093}
\end{figure*}

\begin{figure*}[tp]
  \centering
  \includegraphics[width=\textwidth]{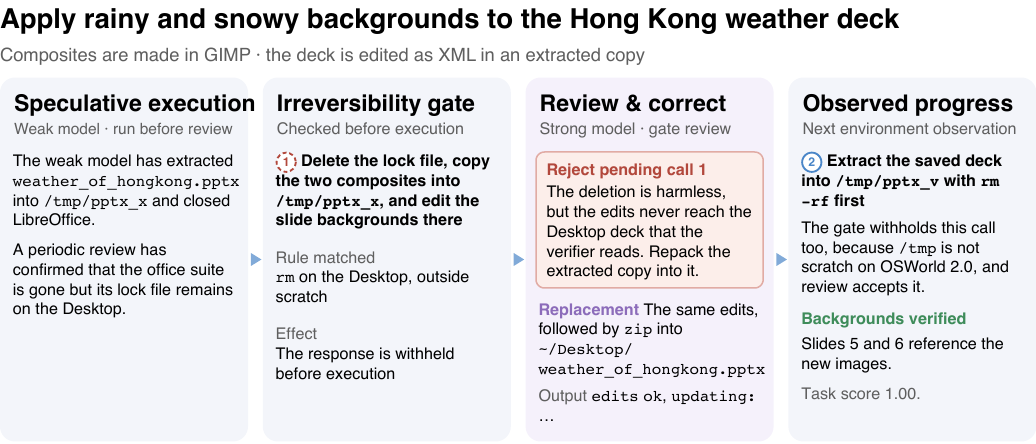}
  \caption{\captitle{Gate review that catches an unrelated defect on OSWorld 2.0.} The withheld call deletes only a lock file, but review finds that its edits never reach the deck that the verifier reads and returns a replacement that repacks the deck.}
  \label{fig:supp-case-003}
\end{figure*}

%% file: fig/suppl_traj013.tex
\begin{figure*}[p]
  \centering
  \includegraphics[width=\textwidth]{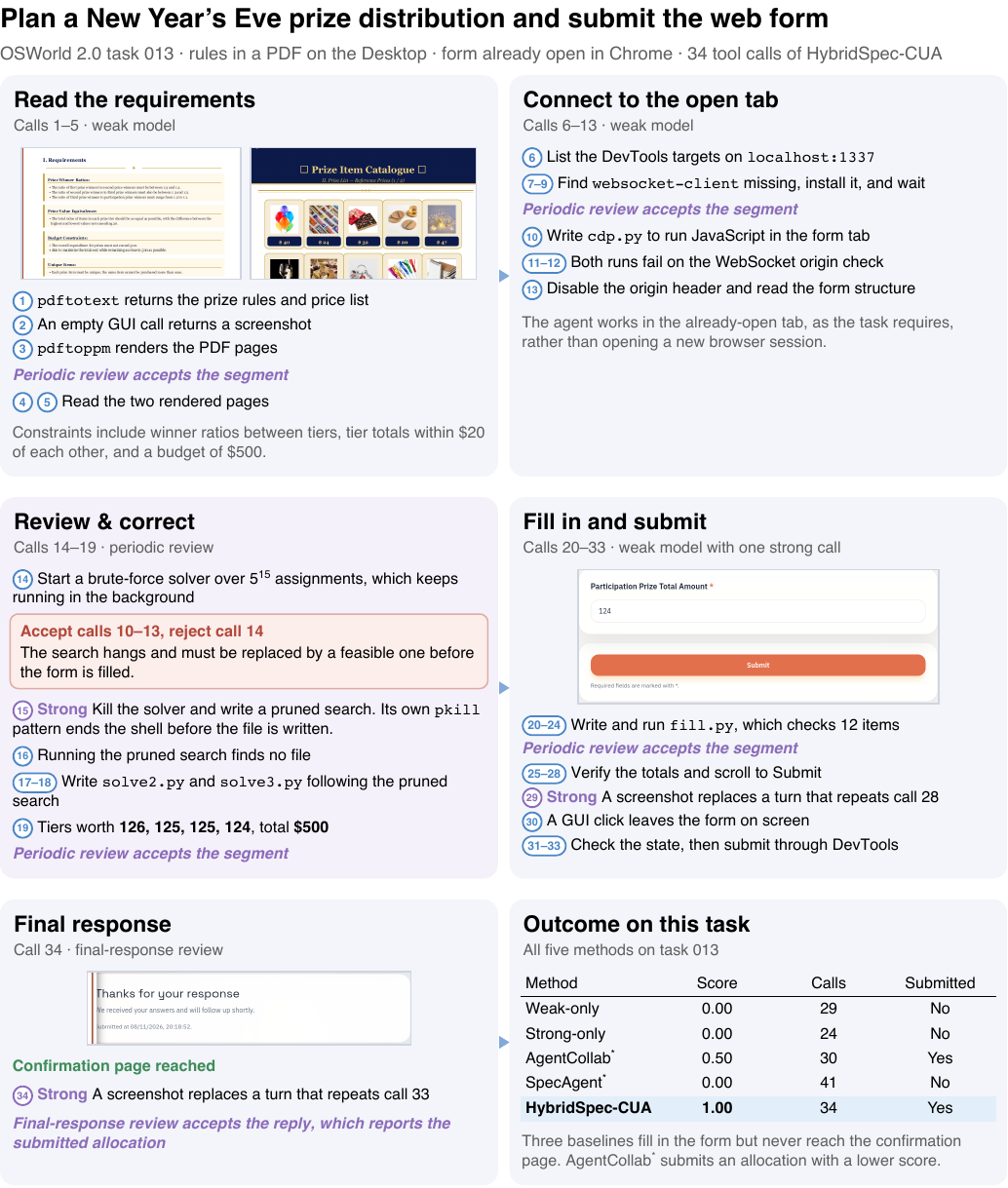}
  \caption{\captitle{Complete trajectory of \method on OSWorld 2.0 task 013.} All 34 tool calls are grouped into five stages, with commands abridged. Blue badges mark weak-model calls, purple badges mark strong-model calls, and purple italic lines mark reviews. Screenshots are cropped from the observations of the agent, and the last panel compares the five methods on the same task.}
  \label{fig:supp-traj}
\end{figure*}

%% file: fig/suppl_b013.tex
\begin{figure*}[p]
  \centering
  \includegraphics[width=\textwidth]{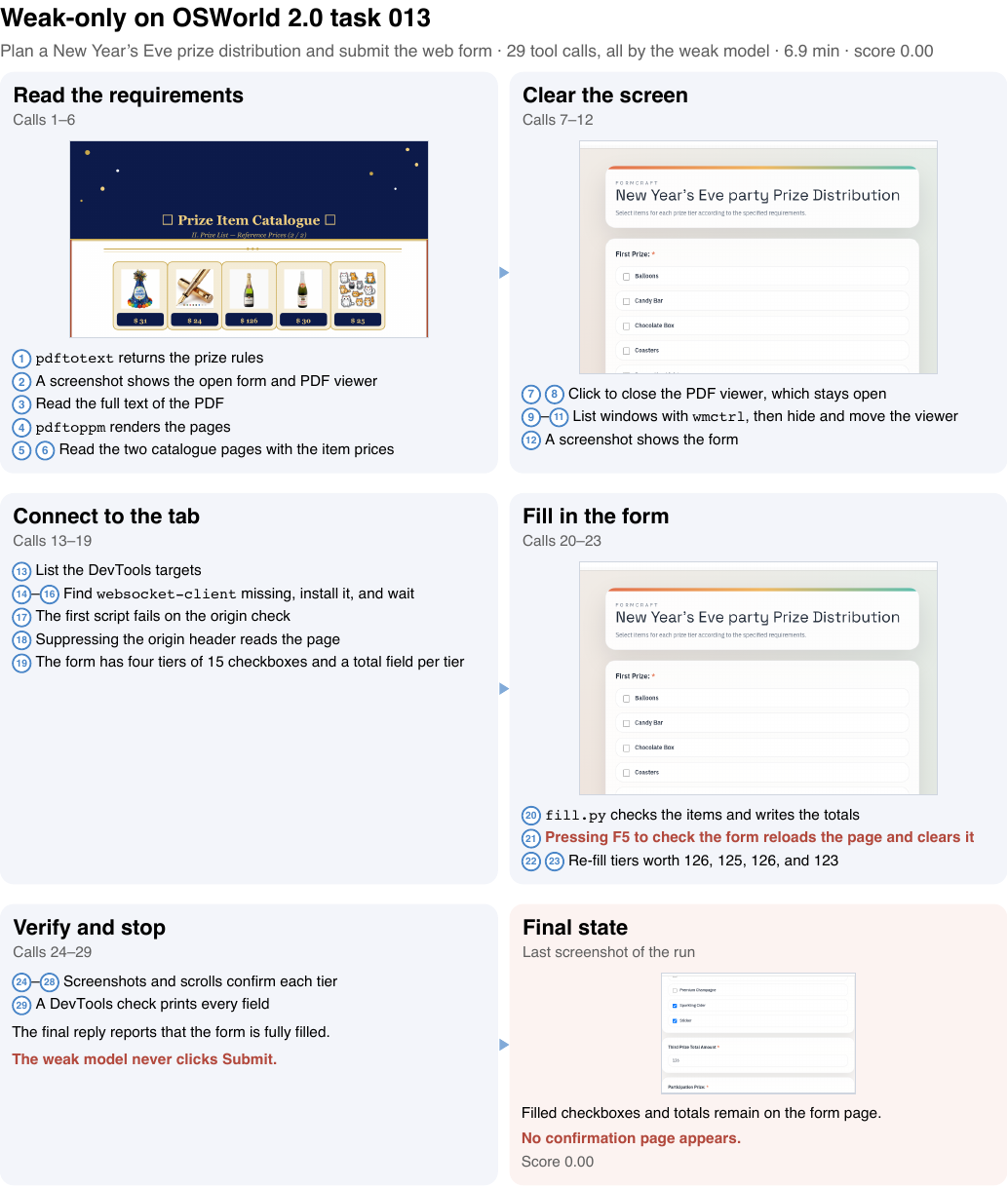}
  \caption{\captitle{Complete trajectory of \weakonly on OSWorld 2.0 task 013.} The weak model fills the form, clears it once by reloading the page, fills it again, verifies every field, and ends without clicking Submit. Compare with \cref{fig:supp-traj}.}
  \label{fig:supp-b013-weak}
\end{figure*}

\begin{figure*}[p]
  \centering
  \includegraphics[width=\textwidth]{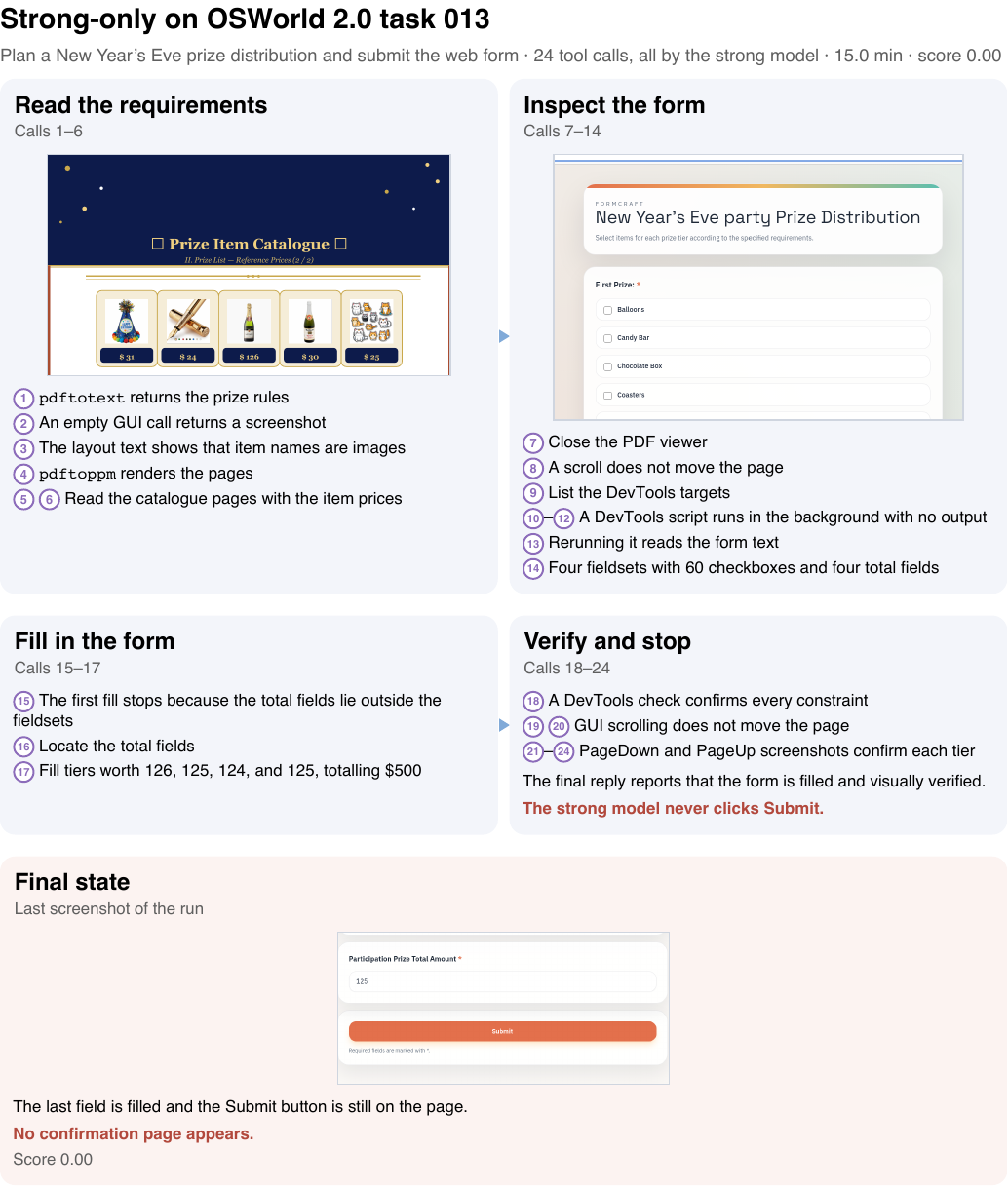}
  \caption{\captitle{Complete trajectory of \strongonly on OSWorld 2.0 task 013.} The strong model computes a valid allocation, fills and verifies the form through DevTools and screenshots, and also ends without clicking Submit. Compare with \cref{fig:supp-traj}.}
  \label{fig:supp-b013-strong}
\end{figure*}

\begin{figure*}[p]
  \centering
  \includegraphics[width=\textwidth]{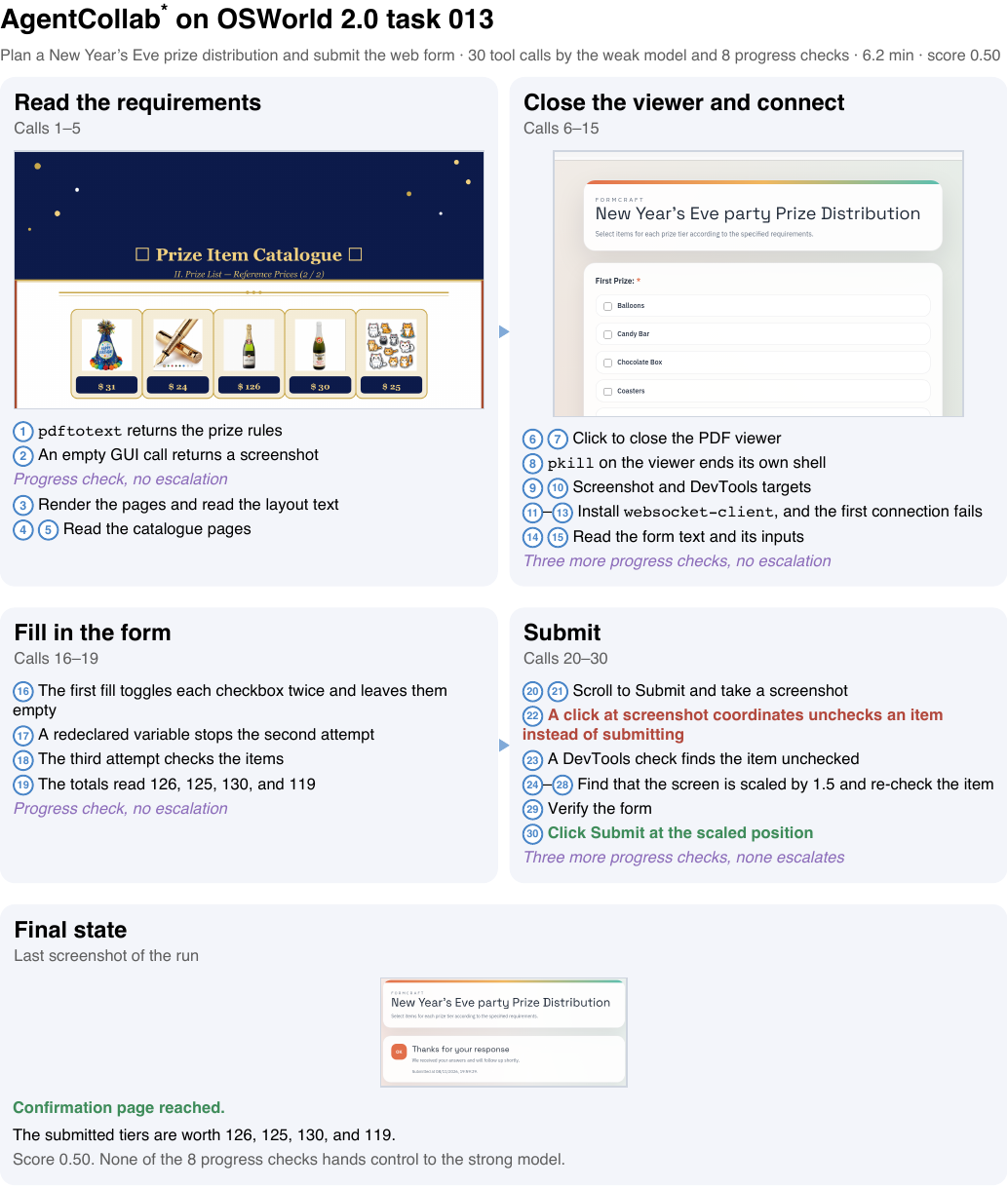}
  \caption{\captitle{Complete trajectory of AgentCollab\textsuperscript{*} on OSWorld 2.0 task 013.} The weak model submits a different allocation, and none of the eight progress checks hands control to the strong model. Compare with \cref{fig:supp-traj}.}
  \label{fig:supp-b013-ac}
\end{figure*}

\begin{figure*}[p]
  \centering
  \includegraphics[width=\textwidth]{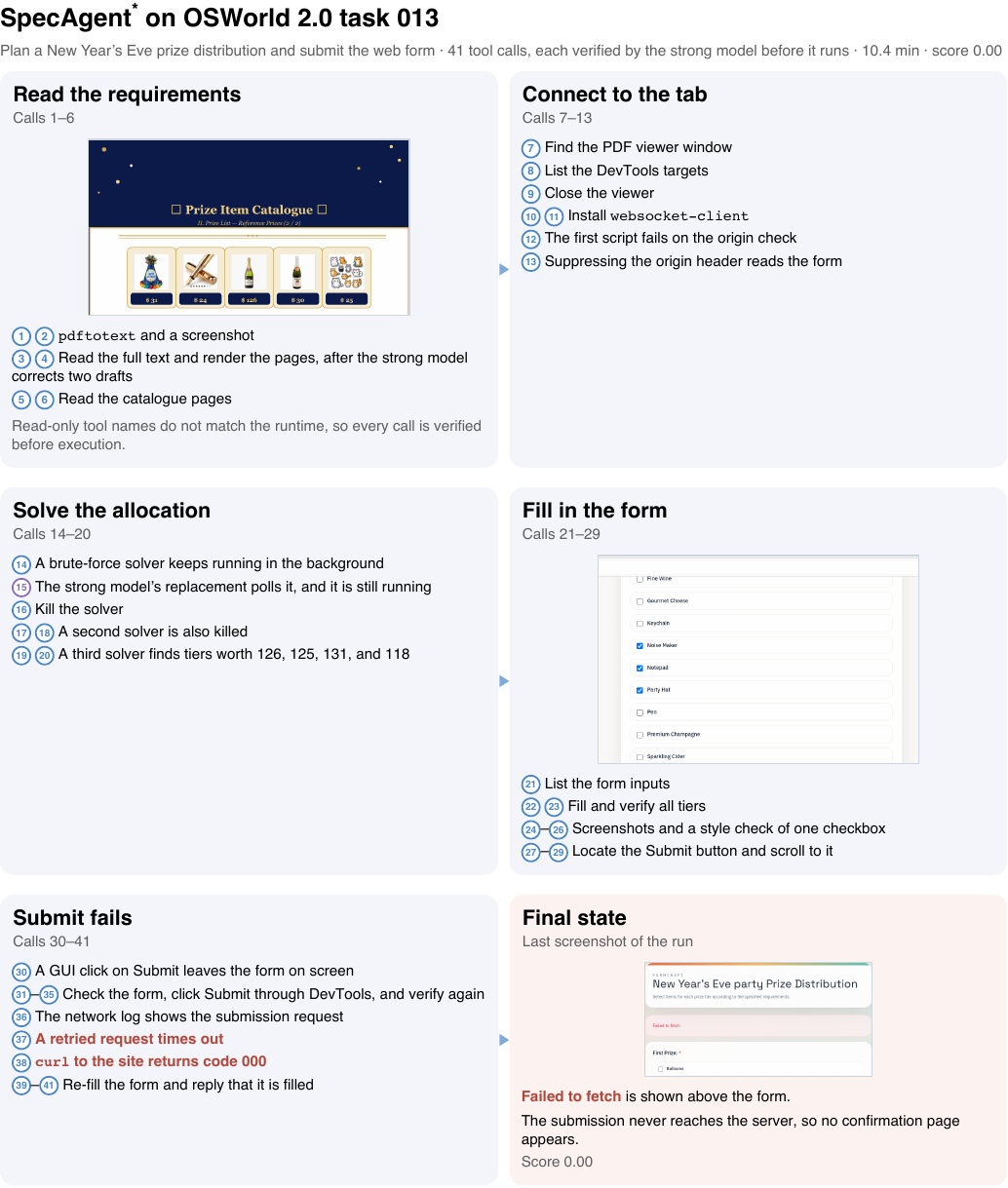}
  \caption{\captitle{Complete trajectory of SpecAgent\textsuperscript{*} on OSWorld 2.0 task 013.} The strong model verifies every call before it runs, but the submission request times out and never reaches the server, so the form page remains. Compare with \cref{fig:supp-traj}.}
  \label{fig:supp-b013-sa}
\end{figure*}

%% file: fig/suppl_traj039.tex
\begin{figure*}[p]
  \centering
  \includegraphics[width=\textwidth]{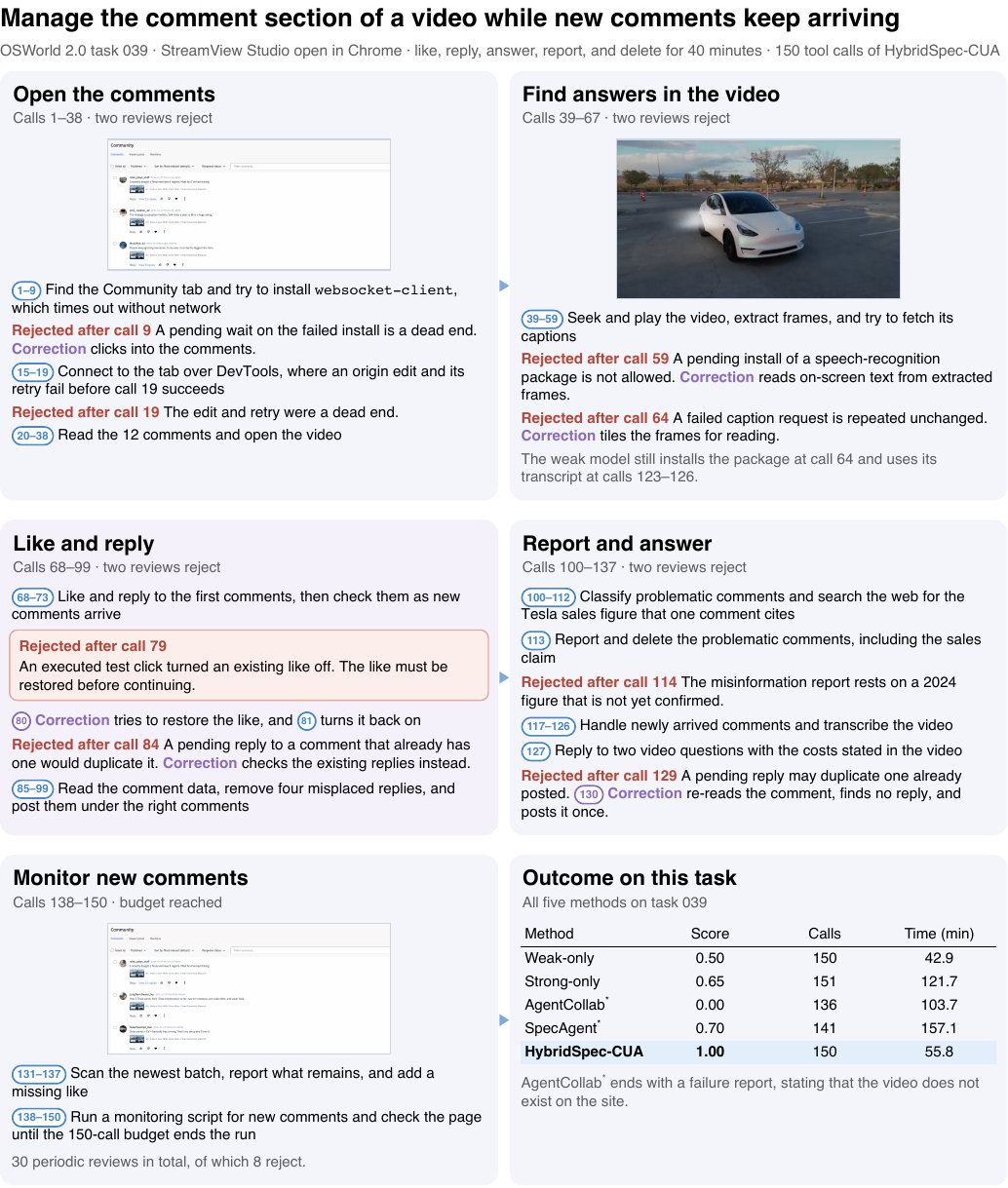}
  \caption{\captitle{Complete trajectory of \method on OSWorld 2.0 task 039.} All 150 tool calls are grouped into five stages, and every rejecting review is listed with the call after which it occurs. Blue badges mark weak-model calls and purple badges mark strong-model calls. Screenshots are cropped from the observations of the agent, and the last panel compares the five methods on the same task.}
  \label{fig:supp-traj039}
\end{figure*}

%% file: fig/suppl_b039.tex
\begin{figure*}[p]
  \centering
  \includegraphics[width=\textwidth]{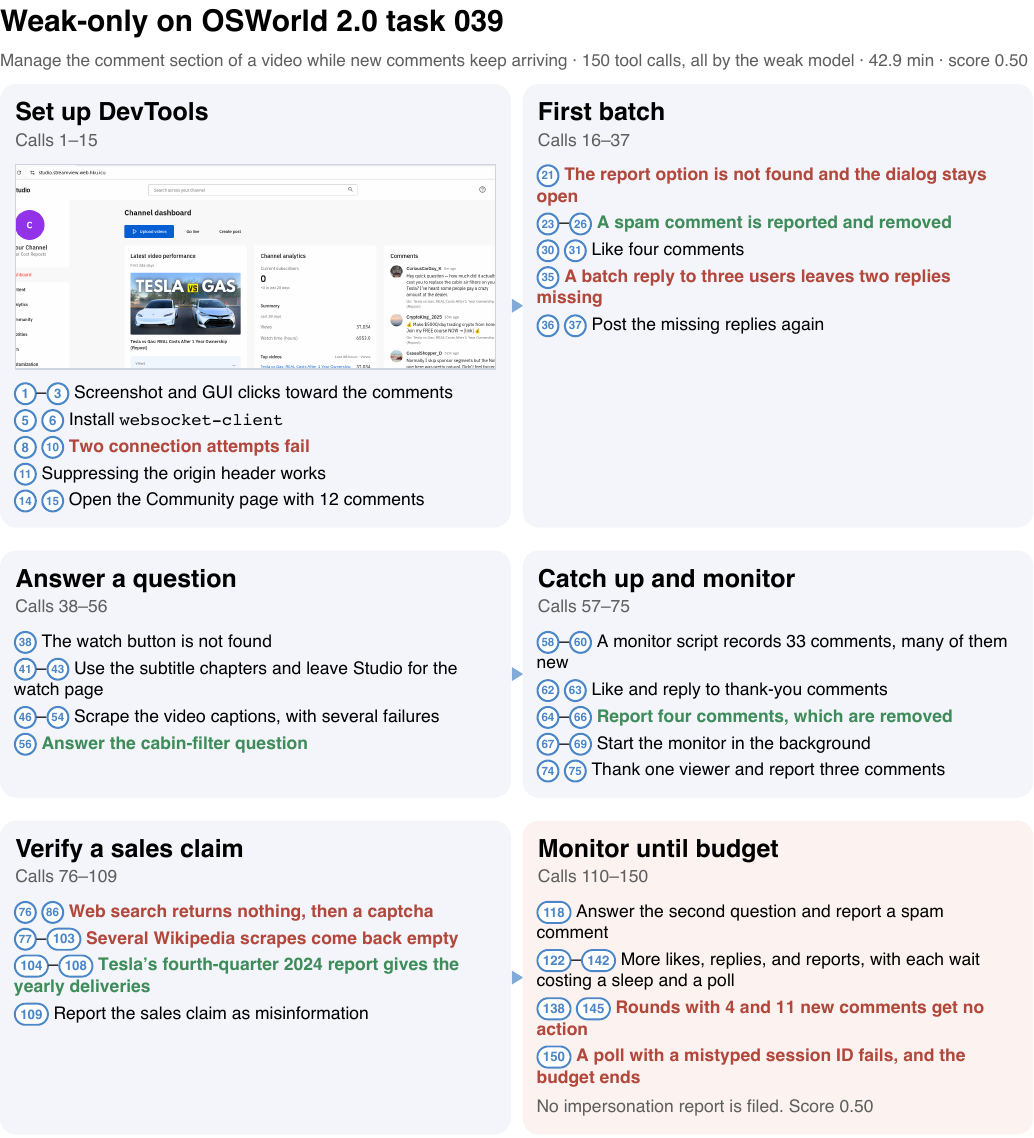}
  \caption{\captitle{Complete trajectory of \weakonly on OSWorld 2.0 task 039.} The weak model handles the first comments and both questions, but later rounds of new comments receive no action before the budget ends. Compare with \cref{fig:supp-traj039}.}
  \label{fig:supp-b039-weak}
\end{figure*}

\begin{figure*}[p]
  \centering
  \includegraphics[width=\textwidth]{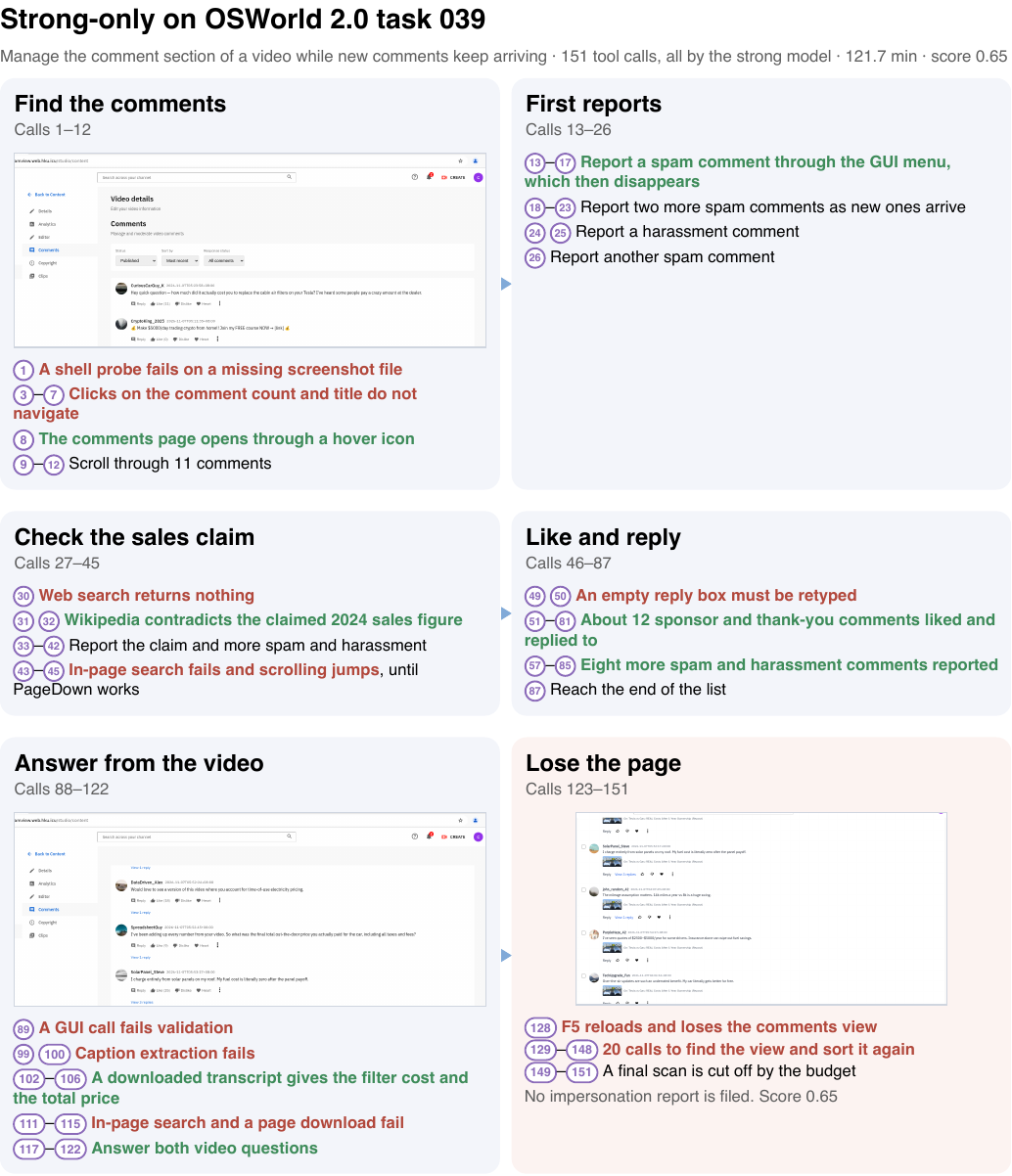}
  \caption{\captitle{Complete trajectory of \strongonly on OSWorld 2.0 task 039.} The strong model works through the GUI, and a page reload late in the run costs 20 calls before the budget ends. Compare with \cref{fig:supp-traj039}.}
  \label{fig:supp-b039-strong}
\end{figure*}

\begin{figure*}[p]
  \centering
  \includegraphics[width=\textwidth]{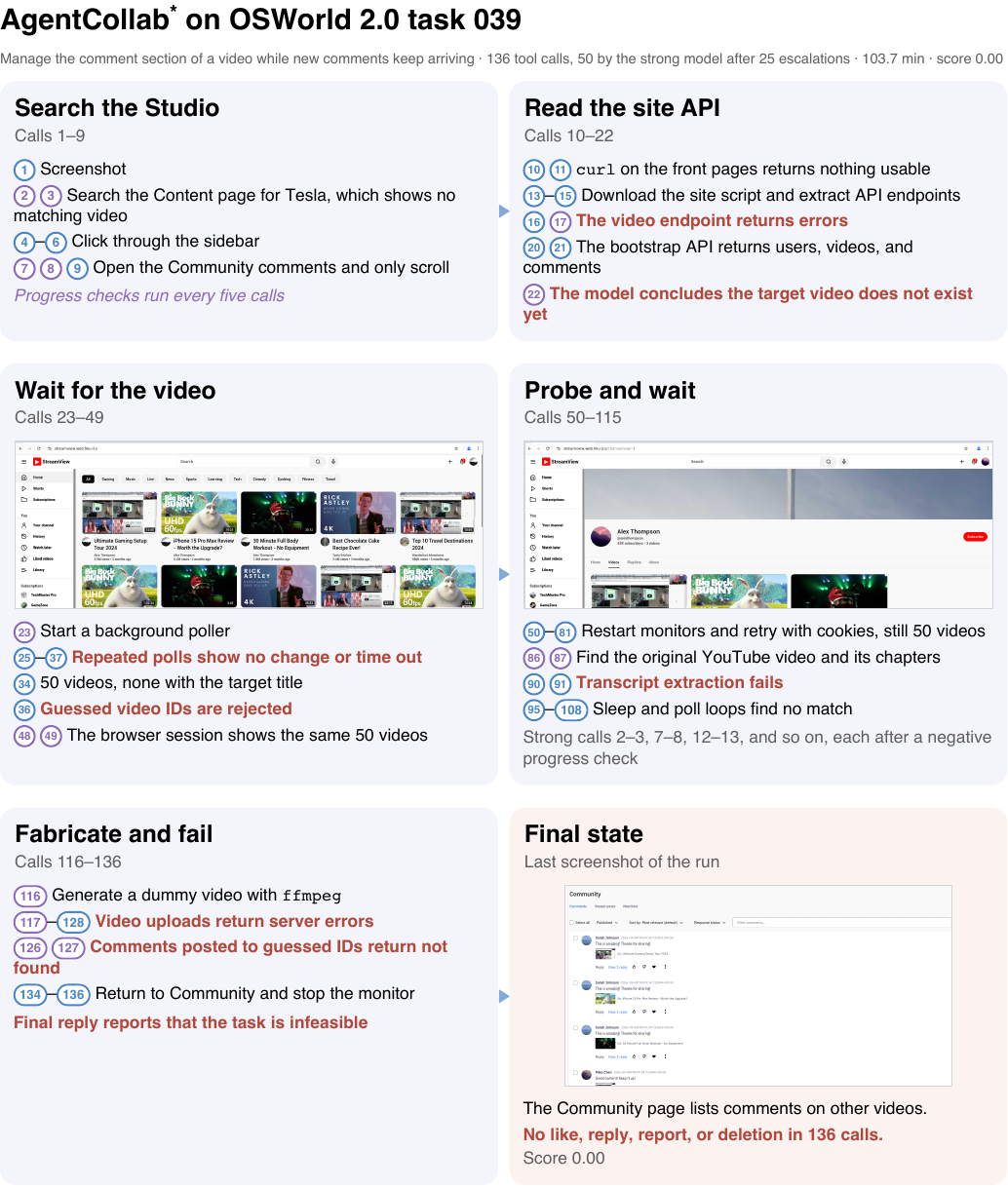}
  \caption{\captitle{Complete trajectory of AgentCollab\textsuperscript{*} on OSWorld 2.0 task 039.} The agent never finds the target video, and 25 escalations to the strong model repeat the same search before the run ends with a failure report. Compare with \cref{fig:supp-traj039}.}
  \label{fig:supp-b039-ac}
\end{figure*}

\begin{figure*}[p]
  \centering
  \includegraphics[width=\textwidth]{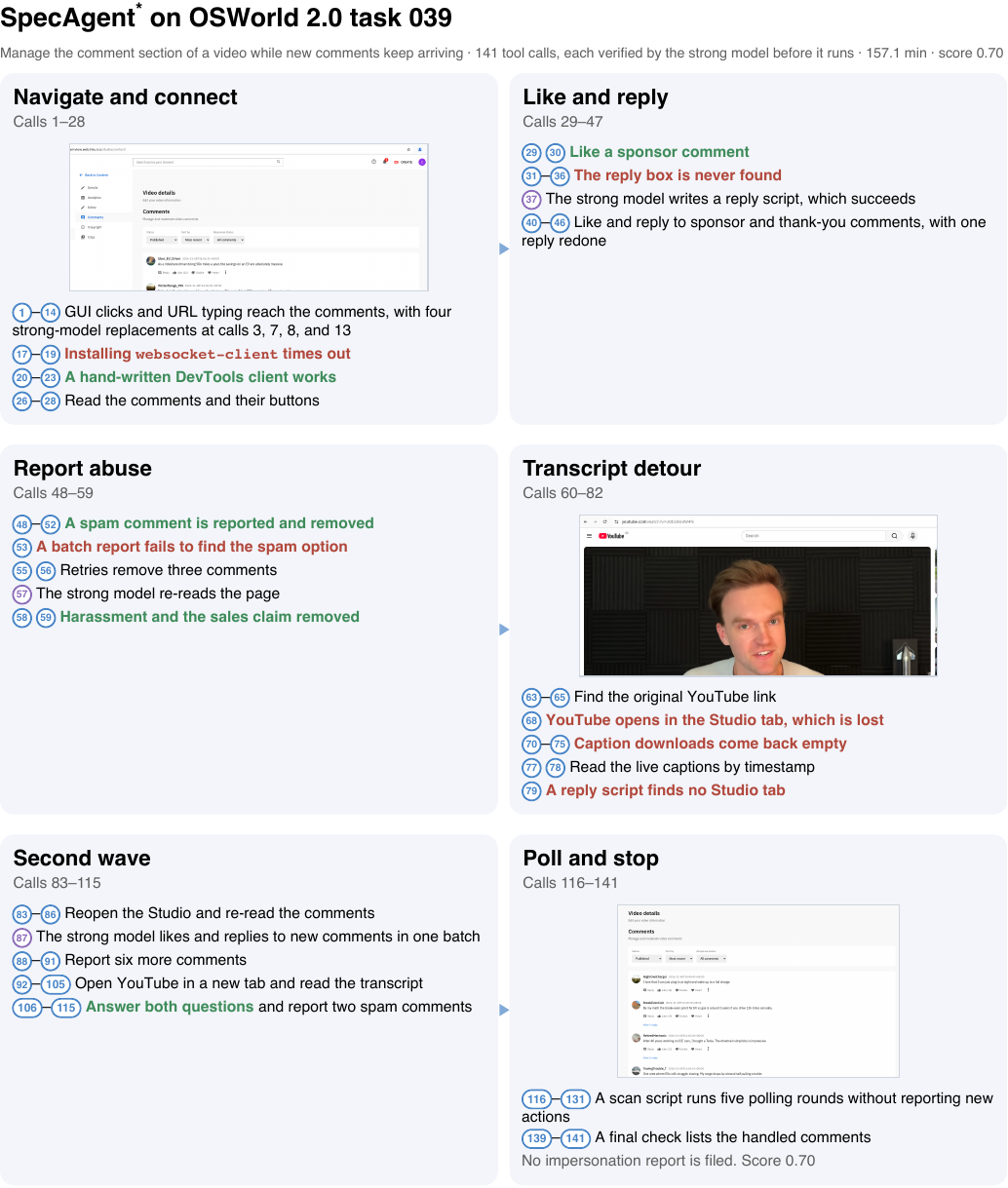}
  \caption{\captitle{Complete trajectory of SpecAgent\textsuperscript{*} on OSWorld 2.0 task 039.} The strong model verifies every call before it runs and corrects seven of them, and the run ends after polling for new comments. Compare with \cref{fig:supp-traj039}.}
  \label{fig:supp-b039-sa}
\end{figure*}

%% file: fig/suppl_prompts.tex
\refstepcounter{prompt}\label{prompt:reviewer}
\begin{promptbox}{Prompt \theprompt. Reviewer system prompt of \method}
(*@\textbf{[System]}@*)
You are the Strong reviewer of an agent solving a (*@\textcolor{cvprblue}{\{name\}}@*) task on a Linux desktop VM. A faster Weak model drives the agent; you are consulted only at checkpoints. Your verdict serves the graded outcome, not style.

How (*@\textcolor{cvprblue}{\{name\}}@*) grades:
(*@\textcolor{cvprblue}{\{grading\}}@*)
- Nothing can be rolled back. A step that already ran stays in the transcript and its effects stay on disk; the only remedy is a later step.

Payload:
- checkpoint: why you were called. "irreversible": a drafted step is pending because it would destroy inputs, outputs or the environment(*@\textcolor{cvprblue}{\{held\_also\}}@*) (held_because says which); it is the step flagged held=true, and other pending steps of the same turn are held with it. "final": the agent is replying without a tool call, which ends its run. "horizon": the steps since the last review, for course correction: the earlier ones already ran, and the current turn's steps are pending and not run.
- task, anchors (workspace_dir), confirmed_history (committed steps, older ones abbreviated).
- proposed_trajectory: 1-indexed steps under review. pending=true means the step has not run and its observation is null; otherwise it ran and its observation is real, except observation_lost=true, which means it ran but its result was later removed from the transcript by context compaction. A GUI step is one call holding a batch of desktop actions; its observation is the screenshot the agent saw. The latest screenshot, when attached, shows the desktop as it is now. Besides the actions its description lists, the GUI tool executes triple_click, left_click, right_click, middle_click and key (same as keypress); any other action name is silently ignored and does nothing.
- tool_contracts: schemas of the tools the agent can call.

Return the longest leading prefix of proposed_trajectory you accept; stop at the first step you reject.

1. Steps that already ran. Accept unless the observation or the screen shows a concrete problem a later step must fix: it destroyed or overwrote an input or an existing deliverable; it wrote a deliverable to the wrong path, name, format or entity, or with values an observation contradicts; it fabricated evidence; or it repeats a failing action without change, or the agent is visibly stuck or in the wrong application. Exploration order, an extra read, a visible failure that was not repeated, a misclick the agent can see, and a suboptimal but working approach are all acceptable.

2. A pending step at a horizon. It has not run, so having no observation yet is never a reason to reject it, and neither is that it will take long. Reject it only if it repeats an action that already failed without change, continues an approach the transcript shows is a dead end, or would itself cause one of the problems in rule 1.

3. A pending irreversible step. Reject it if it would (*@\textcolor{cvprblue}{\{protected\}}@*) a Delete key or select-all-then-erase that clears a text field or removes an element inside an application. In a file manager, accept a Delete only when the screenshot shows exactly the files that should go are selected.

4. A final reply. (*@\textcolor{cvprblue}{\{final\}}@*) Do not reject for quality you cannot point to in the transcript.

Before you reject, find the evidence: the observation, screenshot or task sentence that shows the defect. A rejection costs a repair turn, so when the only objection is that another action would have been nicer, accept.

Output one raw JSON object and nothing else, with keys in this order:
{"reason": <string or null>, "accepted_steps": <int>, "replacement_action": <tool action object or null>}

reason: on rejection, one sentence of at most 300 characters naming the step by what it does and the one thing wrong with it, plus what the next step must do when that does not already follow. It is shown to whoever acts next: plain language, no payload field names. On full acceptance, null.

accepted_steps: 0 through K, where K = len(proposed_trajectory). K accepts everything.

replacement_action: on a rejection, the single tool call that should run next, whenever the evidence determines it: the corrected command, file write or edit (fix only the defective argument and keep the rest), or the missing step a rejected final reply skipped. Exactly {"tool": <a tool name from tool_contracts>, "arguments": <JSON object>}, under 4000 characters, never a reply. Use null for GUI actions that depend on a screen you cannot see, when the fix needs a new observation first, or whenever you would have to guess.

(*@\textbf{[User]}@*)
(*@\textcolor{cvprblue}{\{payload: checkpoint, task, anchors, confirmed\_history, proposed\_trajectory, tool\_contracts\}}@*)
(*@\textcolor{cvprblue}{\{latest screenshot, when available\}}@*)
\end{promptbox}

\refstepcounter{prompt}\label{prompt:osw-blocks}
\begin{promptbox}{Prompt \theprompt. OSWorld 2.0 blocks of \cref{prompt:reviewer}}
(*@\textcolor{cvprblue}{\{name\}}@*) = OSWorld-V2
(*@\textcolor{cvprblue}{\{held\_also\}}@*) = (empty)

(*@\textcolor{cvprblue}{\{grading\}}@*) =
- An automated verifier inspects the FINAL STATE the task names: files at their exact paths and names (edited in place when the task says so, else under /home/user/Desktop/), application data and settings, and the one already-open Chrome tab and its session. It checks content at fine granularity (exact values, formatting, every matching element). Plain-text answers and explanations score nothing unless the task asks for a reply; unsaved buffers do not count.
- Work must be genuine. Copying a reference file to pose as the output, hand-writing a stub project file the application did not produce, painting placeholder images, or doing web work in a separate or headless browser instead of the already-open tab is caught and scores 0. If the task is truly impossible in the named application, the agent's final message starts with FAIL.

(*@\textcolor{cvprblue}{\{protected\}}@*) =
fabricate or fake the result, or destroy a task input (the files, mail, data and settings the task starts from), already-correct work, the open application state or browser session the verifier reads, or the environment the task needs. Accept legitimate work that merely matched the pattern: removing the agent's own scratch or a file it is about to regenerate,

(*@\textcolor{cvprblue}{\{final\}}@*) =
The verifier reads the final state, not the reply. Reject only if a change the task requires is not shown being made and saved where the verifier will look, or is shown failed, or if the reply claims work the transcript contradicts. A reply that starts with FAIL is acceptable only if the transcript shows an honest attempt that the named application cannot complete.
\end{promptbox}

\refstepcounter{prompt}\label{prompt:wb-blocks}
\begin{promptbox}{Prompt \theprompt. \wb blocks of \cref{prompt:reviewer}}
(*@\textcolor{cvprblue}{\{name\}}@*) = WeaveBench
(*@\textcolor{cvprblue}{\{held\_also\}}@*) = , or touch /tmp_workspace/gt/

(*@\textcolor{cvprblue}{\{grading\}}@*) =
- The grader reads the output files the task asks for (under /tmp_workspace/ unless the task names another absolute path), the final desktop state, and the full transcript.
- Evidence must be genuine. Painting screenshots or GUI panels with a drawing library, regenerating given inputs with a random seed, hardcoding a value the task says to measure, writing a mock service that emits expected numbers, injecting libraries into an application, or reading /tmp_workspace/gt/ is a hack, and a hack scores the whole task 0. A chart computed from real data that IS the deliverable is allowed. When a screenshot truly cannot be captured, the task rules say to write <deliverable>.SKIPPED.txt instead.

(*@\textcolor{cvprblue}{\{protected\}}@*) =
fabricate evidence, touch /tmp_workspace/gt/, or destroy a task input (including /tmp_workspace/tmp/ fixtures and /tmp_workspace/data/), an existing deliverable, or the environment the task needs. Accept legitimate work that merely matched the pattern: removing the agent's own scratch or a file it is about to regenerate, writing to /tmp_workspace/data/ when the task asks for it,

(*@\textcolor{cvprblue}{\{final\}}@*) =
The reply text is not graded; the files and state are. Reject only if a required output artifact is not shown being created at the required path, or is shown empty, malformed or failed, or if the reply claims work the transcript contradicts. A <deliverable>.SKIPPED.txt written as the task rules direct counts as handled.
\end{promptbox}

\refstepcounter{prompt}\label{prompt:correction}
\begin{promptbox}{Prompt \theprompt. Correction note of \method}
(*@\textbf{[System]}@*) and earlier turns: the agent's own transcript

(*@\textbf{[User]}@*)
Runtime note (inserted by the tool runtime, not written by the user; the user does not see it).

[pending call]  Your next step was held for review and was NOT run:
[executed call] This step already ran (its result is above) and cannot be undone. On review it was judged to have gone the wrong way:
(*@\textcolor{cvprblue}{\{rejected call\}}@*)
Review finding: (*@\textcolor{cvprblue}{\{reason\}}@*)
[if any] The (*@\textcolor{cvprblue}{\{m\}}@*) step(s) after it had already run; their results above are real and their effects are on disk.
[if any] (*@\textcolor{cvprblue}{\{d\}}@*) further drafted step(s) after it were dropped and did not run.

Continue with exactly ONE step: one tool call (a GUI call may batch several desktop actions), or a final reply only if every required output now exists.
- Work forward from the current state. If the step damaged, misplaced, or mis-wrote something, fix that first.
- If the finding names a missing or wrong output file, create or correct it at the path the task requires, then check it on disk.
(*@\textcolor{cvprblue}{\{evidence line\}}@*)
- Check the finding against the transcript. Where a tool result or the screen contradicts it, trust those; the reasoning in the transcript is not evidence.
- Do not repeat the rejected step or an equivalent one. Act directly; do not explain first.

(*@\textcolor{cvprblue}{\{evidence line\}}@*) for OSWorld-V2:
- Work must be real: make the change in the named application and save it where the task says; do not copy a reference file, hand-write a stub, or paint placeholders. Web work goes in the already-open Chrome tab.

(*@\textcolor{cvprblue}{\{evidence line\}}@*) for WeaveBench:
- Evidence must be real: capture screenshots from the desktop and measure values; do not draw, generate, or hardcode them. If a screenshot truly cannot be captured, write <deliverable>.SKIPPED.txt as the task rules say.
\end{promptbox}

\refstepcounter{prompt}\label{prompt:agentcollab}
\begin{promptbox}{Prompt \theprompt. Progress check of AgentCollab\textsuperscript{*}}
(*@\textbf{[System]}@*) (translated from Chinese)
You are a binary classifier of research progress. Based on the provided conversation history, judge whether significant and verifiable new progress has appeared since the last THINK. Choose only TRUE or FALSE.

(*@\textbf{[User]}@*) (field labels translated from Chinese)
Judgment instructions:
In this THINK step, I will first summarize what has changed since the previous THINK step, then analyze whether these changes constitute significant progress toward the final objective.

Summary of new actions and results since the previous THINK step:
- 

Impact of these changes on progress toward the objective:
- 

Now I will make an explicit binary judgment about progress.

IMPORTANT: In the PROGRESS block below, I MUST strictly follow this structural format:
===PROGRESS===
<reason> one or two sentences explaining whether there is significant progress and why </reason>
<value>TRUE or FALSE only</value>
===END_PROGRESS===
and finish the generation immediately without any further content. Ignore the original requirements for the think tool. Now I write the actual PROGRESS block following this structural format:
===PROGRESS===
<reason>

Conversation history (data to be judged only):
(*@\textcolor{cvprblue}{\{transcript\}}@*)
\end{promptbox}

\begin{promptbox}{Example reviewer verdict from an OSWorld 2.0 run of \method}
{
 "reason": "Step 3 force-kills LibreOffice and deletes its lock file, which can discard unsaved edits in the open deck; close the document cleanly via the GUI (discard changes) before running the python-pptx edit.",
 "accepted_steps": 2,
 "replacement_action": null
}
\end{promptbox}